%% file: 0_main.tex
\documentclass[11pt,letterpaper,logo]{style}

\usepackage{bm}
\usepackage{fontawesome5}
\usepackage{tikz}
\usetikzlibrary{arrows.meta,positioning}
\usepackage{float}
\usepackage{longtable}
\usepackage[above]{placeins}
\usepackage{wrapfig}
\floatstyle{ruled}
\newfloat{algorithm}{t}{loa}
\floatname{algorithm}{Algorithm}
\floatstyle{plain}
\input{visual_style}
\definecolor{i2srow}{HTML}{EFF5FA}
\definecolor{groupgray}{HTML}{F3F5F6}

\title{From Intervention to Skill: Evolving Small--Large Language Model Collaboration}
\runningtitle{From Intervention to Skill: Evolving Small--Large Language Model Collaboration}
\input{paper_metadata}
\hypersetup{pdftitle={From Intervention to Skill: Evolving Small--Large Language Model Collaboration}}

\begin{document}

\input{00_abstract}
\maketitle

\begingroup
\raggedbottom
\setlength{\textfloatsep}{12pt plus 2pt minus 2pt}
\input{01_introduction}
\input{02_related_work}
\endgroup
\input{03_problem_setting}
\input{04_method}
\begingroup
\input{05_experiments}
\input{06_conclusion}
\endgroup
\input{07_ai_use}

\clearpage
\appendix
\input{appendix_contents}
\input{appendix_A_method_details}
\input{appendix_B_experimental_protocol}
\input{appendix_C_results}
\input{appendix_D_prompts}
\input{appendix_E_discussion_limitations}

\end{document}

%% file: visual_style.tex
\definecolor{i2sBlue}{HTML}{0072B2}
\definecolor{i2sTeal}{HTML}{009E73}
\definecolor{i2sOrange}{HTML}{D55E00}
\definecolor{i2sGold}{HTML}{E69F00}
\definecolor{i2sMuted}{HTML}{5D6570}
\definecolor{i2sInk}{HTML}{26313B}

%% file: paper_metadata.tex
\PublicDate{2026-10-25}
\author{%
    {\Authfont
    Zhenning~Shi\textsuperscript{1}\quad
    Ran~Wei\textsuperscript{2}\quad
    Ning~Song\textsuperscript{2}\quad
    Yongqi~Li\textsuperscript{1}\advisor}\\
    {\Affilfont
    \textsuperscript{1}The Hong Kong Polytechnic University \quad
    \textsuperscript{2}Hangzhou Diagens Biotechnology Co., Ltd}\\
    \texttt{zhenning.shi@connect.polyu.hk, liyongqi0@gmail.com}
}
\hypersetup{pdfauthor={Zhenning Shi, Ran Wei, Ning Song, Yongqi Li}}

\newcommand{\CodeRepository}{https://github.com/ModalityDance/I2S}
\newcommand{\TitleLinks}{%
    \centering
    \vspace{6pt}
    {\noindent\absfont\fontsize{11}{13}\selectfont
    \faGithub\ GitHub: \url{https://github.com/ModalityDance/I2S}\par}%
}

%% file: 00_abstract.tex
\begin{abstract}

Small--large language model collaboration improves inference efficiency by
assigning routine decisions to a smaller model and invoking a stronger model
when additional capability is needed. Existing approaches primarily optimize
this allocation for the current interaction, leaving the value of a
large-model intervention largely transient. We study whether past interventions
can instead enable collaboration to evolve.
We introduce Intervention-to-Skill (I2S), which converts execution-supported
large-model interventions into reusable skills. I2S localizes the
decision opportunity at which stronger assistance is requested, grounds its effect in environment
feedback, and uses trajectory context to identify a reusable procedural
residual. The resulting skills persist across tasks and evolve with new
evidence, allowing the effective small-model policy to improve while both
acting models remain fixed.
Across ALFWorld, WebShop, and ScienceWorld with Qwen3-8B paired with
Qwen3-32B, DeepSeek-V4-Flash, and Gemini-2.5-Flash, I2S consistently improves
task quality over strong routing and skill-based baselines. Compared with SkillGen, task-quality gains reach
27.1 score points and weighted token usage is reduced by up to 63.2\%.
As skills accumulate, task quality increases while large-model
involvement decreases, and acquired skills are repeatedly reused in later
small-model decisions. These results establish small--large collaboration as
a cumulative adaptation process in which previous assistance reshapes the
future division of labor between models.

\end{abstract}

%% file: 01_introduction.tex
\section{Introduction}
\label{sec:introduction}

Language model agents increasingly solve interactive tasks through iterative
loops of reasoning, action, and environment feedback
\citep{yao2023react,wang2024voyager}. Large language models provide strong
language understanding and reasoning capabilities, but relying on them for
every step of a long interaction trajectory incurs substantial inference cost
\citep{chen2024frugalgpt,lin2023swiftsage}. A practical alternative is
small--large language model collaboration: a smaller model serves as the
default executor, while a stronger model is invoked only when additional
capability is needed, which we refer to as an \emph{intervention}
\citep{lin2023swiftsage,narayan2025minions}. Since interventions are costly,
the central challenge is to carefully invoke the larger model only where it
provides sufficient value.

Existing work on small--large collaboration has largely explored how to
allocate computation across models. These methods operate at two levels:
request-level methods, such as cascades and routers, choose which model handles
an entire request
\citep{chen2024frugalgpt,ding2024hybridllm,ong2025routellm,
dekoninck2025unified}, whereas step-level methods, such as confidence-aware
approaches, make the same decision within a reasoning or interaction trajectory
\citep{chuang2025confidence,zhang2026corea,kapoor2026trim,
zhang2026hera}. However, these methods optimize allocation only within the
current interaction, and the benefit does not persist once that interaction
ends. When a similar procedural difficulty appears again, the large model may
therefore need to be invoked again for the same kind of assistance. An ideal
collaborative system should not only allocate assistance efficiently, but also
learn from the assistance it has already received. We therefore ask:
\emph{Can past interventions become reusable knowledge that reduces repeated
large-model assistance on future tasks?}

\begin{figure*}[t]
    \centering
    \includegraphics[width=\textwidth]
    {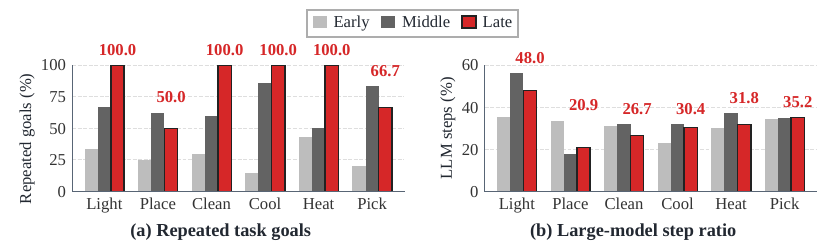}
    \caption{
    \textbf{Illustration of repeated tasks and large-model reliance in
    small--large language model collaboration.}
    Results are shown for AutoMix~\citep{aggarwal2024automix} with Qwen3-8B+32B~\citep{qwen3technicalreport} on
    ALFWorld~\citep{shridhar2021alfworld}.
    Panel (a) shows the fraction of tasks whose goals have appeared
    earlier.
    Panel (b) shows the fraction of decision steps executed by the large model.
    }
    \label{fig:motivation}
\end{figure*}

The above issue becomes particularly important when related tasks recur over
deployment. As shown in Figure~\ref{fig:motivation}, in the late stage,
86.1\% of tasks on average repeat a goal seen earlier in the same task
stream, yet large-model reliance does not decline correspondingly: even in the
late stage, the large model still executes 32.2\% of decision steps on average.
Such recurrence creates opportunities to reuse knowledge from earlier
assistance. An intervention can reveal reusable procedural structure beyond the
action itself, including how to order actions, verify outcomes, or recover from
failures. We characterize
this reusable structure as a \emph{procedural residual}. Capturing such
residuals allows an intervention to contribute beyond the task on which it was
originally needed.

Motivated by this gap, we introduce Intervention-to-Skill (I2S), which
turns large-model interventions that produce observable environment feedback
into reusable skills. The small-model proposal and the corresponding
large-model action locate the decision where assistance was requested.
Execution feedback records the intervention's local outcome, while the
completed trajectory provides the context needed to interpret that outcome
within the task procedure. I2S combines this evidence to extract a procedural
residual and represent it as a skill with observable applicability conditions,
ordered steps, and outcome checks. These skills persist across
tasks and evolve as new evidence becomes available. Both acting models remain
fixed throughout deployment, while accumulated skills change the effective
small-model policy.

We evaluate I2S on ALFWorld, WebShop~\citep{yao2022webshop}, and
ScienceWorld~\citep{wang2022scienceworld}, with Qwen3-8B as the small model
and various large-model backends, including Qwen3-32B,
DeepSeek-V4-Flash~\citep{deepseekai2026deepseekv4}, and
Gemini-2.5-Flash~\citep{comanici2025gemini25}. Experiments across these
environments and large-model backends show that I2S consistently improves
task quality over strong routing and skill-based baselines. Compared with
SkillGen, the largest task-quality gain reaches 27.1 points and weighted token
usage is reduced by as much as 63.2\%. Beyond performance, the deployment
trajectories show a progressive shift toward higher task quality and lower
large-model involvement as skills accumulate. Acquired skills are repeatedly
reused in later small-model decisions, while confidence calibration further
improves selective intervention decisions. These results support a view of
small--large collaboration as a cumulative adaptation process in which
previous assistance changes the future division of labor between models.

In summary, our contributions are as follows:
\begingroup
\begin{itemize}
    \item We formulate evolving small--large collaboration over ordered
    deployment streams, where procedural knowledge acquired from earlier
    interventions changes the effective small-model policy across tasks while
    both acting models remain fixed.

    \item We introduce I2S, which turns large-model interventions with
    observable environment feedback into reusable procedural skills by
    combining proposal--intervention contrast, execution feedback, trajectory
    context, and evidence-supported refinement across tasks.

    \item We evaluate evolving collaboration across interactive environments
    and large-model backends, demonstrating improved task quality and
    efficiency together with persistent cross-task skill reuse and reduced
    dependence on repeated large-model assistance.
\end{itemize}
\endgroup

%% file: 02_related_work.tex
\section{Related Work}
\label{sec:related_work}

\paragraph{Efficient Small--Large Model Collaboration.}
Small--large model collaboration improves inference efficiency by allocating
computation across models with different capability and cost profiles.
Cascading and routing methods decide whether a request should be handled by a
smaller or stronger model
\citep{chen2024frugalgpt,ding2024hybridllm,aggarwal2024automix,
ong2025routellm,dekoninck2025unified,zhao2024eagle}.
More recent work extends this idea to finer-grained decisions through
confidence-aware routing, adaptive escalation, and step-level coordination in
reasoning and interactive tasks
\citep{chuang2025confidence,zhang2026corea,kapoor2026trim,
zhang2026hera}.
These methods primarily improve how model capacity is allocated during the
current interaction. I2S studies a complementary dimension in which a
large-model intervention can also create skills that remain available to
future interactions.

\paragraph{Procedural Memory and Skill Learning.}
Language agents can also improve across tasks by retaining reusable experience
outside the model parameters. Prior work stores verbal feedback and distilled
experience
\citep{shinn2023reflexion,zhao2024expel},
organizes recurring interaction patterns into workflows or programmatic skills
\citep{wang2025awm,wang2025programmatic},
and develops structured procedural memories with mechanisms for retrieval,
refinement, verification, and skill synthesis
\citep{fang2026memp,cao2026reme,mi2026skillpro,
suzgun-etal-2026-dynamic,ma2026skillgen}.
Related systems further show that accumulated experience can support transfer
and adaptation across tasks
\citep{wang2024voyager,zheng2025skillweaver,
ouyang2026reasoningbank,yu2026polyskill}.
I2S acquires reusable skills from selectively triggered
small--large interventions grounded in execution evidence, using each intervention to identify a reusable procedural residual.

\paragraph{Large-to-Small Capability Transfer.}
Knowledge distillation transfers capabilities from stronger models to smaller
ones through parameter optimization using teacher supervision
\citep{hinton2015distilling,hsieh2023distilling,
gu2024minillm,ko2024distillm}.
Recent approaches improve this transfer using model-generated rationales,
student trajectories, and adaptive teacher supervision
\citep{hsieh2023distilling,agarwal2024onpolicy,jang2026veto}.
On-policy distillation further reduces teacher--student distribution mismatch
by training on states or outputs generated by the student itself
\citep{agarwal2024onpolicy,zhang2026prefix,jang2026veto},
while related work explores stronger-to-weaker transfer in interactive and
agentic settings
\citep{nourzad2026mira,yao2026mera}.
I2S retains the large-to-small transfer objective while keeping both acting
models fixed during deployment. The knowledge exposed by large-model interventions is transferred through external skills that remain available to later small-model decisions. In this sense, I2S
connects selective model collaboration with reusable skill acquisition,
allowing stronger assistance to influence future small-model behavior without
online parameter updates.

%% file: 03_problem_setting.tex
\section{Problem Formulation}
\label{sec:evolving_collaboration}

\paragraph{Deployment stream and skill state.}
We study small--large collaboration over an ordered stream of interactive
tasks $x_{1:T}=(x_1,\ldots,x_T)$, where related tasks may share reusable
procedural knowledge. A small language model $M_s$ acts as the default
executor, while a larger model $M_l$ provides selective assistance. At the
start of task $t$, the system carries an external skill state
$K_t=\{\omega_i\}_{i=1}^{N_t}$ containing skills acquired from earlier
collaboration. Both acting models remain fixed throughout deployment. Given
the current task, interaction history $h_{t,j}$, and skill state, the effective
small-model policy is
\begin{equation}
\pi^{\mathrm{eff}}_{s,t}
\bigl(\cdot \mid x_t,h_{t,j}\bigr)
=
M_s\bigl(\cdot \mid x_t,h_{t,j},K_t\bigr).
\label{eq:effective_policy}
\end{equation}
The collaboration can therefore evolve without changing the acting model
parameters. What changes across deployment is the skill state available
to the small-model path.

\paragraph{Execution and adaptation timescales.}
Execution and adaptation have distinct timescales. During task $t$, the
skill state $K_t$ remains fixed while the system interacts with the
environment and records a trajectory $\tau_t$ and intervention
events $E_t$. Cross-task adaptation occurs only after the task ends
\begin{align}
(\tau_t,E_t)
&=
\operatorname{Execute}_{\pi}
\bigl(x_t,M_s,M_l,K_t\bigr),
\label{eq:execute}
\\
K_{t+1}
&=
\operatorname{Update}_{\pi}
\bigl(K_t,\tau_t,E_t\bigr).
\label{eq:update}
\end{align}
Within-task decisions therefore use a fixed snapshot of the available
skill state. After each task, I2S uses the collected intervention evidence to acquire or
refine skills for future tasks. Section~\ref{sec:i2s} specifies how I2S
turns supported intervention evidence into such updates.

\paragraph{Evolving collaboration objective.}
Conventional routing allocates model capacity given
the skills currently available. Evolving collaboration also
changes the skill state that will condition later decisions. Let $q_t(\pi)$ denote
task quality and $w_t(\pi)$ the complete-stream weighted token usage
attributed to task $t$. For a target quality level $Q_{\mathrm{target}}$, we
characterize efficient collaboration by
\begin{equation}
\min_{\pi\in\Pi}
\frac{1}{T}\sum_{t=1}^{T} w_t(\pi)
\qquad
\text{s.t.}
\qquad
\frac{1}{T}\sum_{t=1}^{T} q_t(\pi)
\geq Q_{\mathrm{target}}.
\label{eq:evolving_objective}
\end{equation}
The evaluation in Section~\ref{sec:experiments} instantiates $w_t$ using the
complete-stream weighted token measure. Routing improves allocation under the
current skill state, while evolving collaboration can change that
state so that assistance acquired earlier reshapes the future division of labor
between models.

%% file: 04_method.tex
\section{Intervention-to-Skill}
\label{sec:i2s}

\subsection{Framework Overview}
\label{sec:i2s_overview}

\begin{figure}[t]
    \centering
    \includegraphics[width=\textwidth]{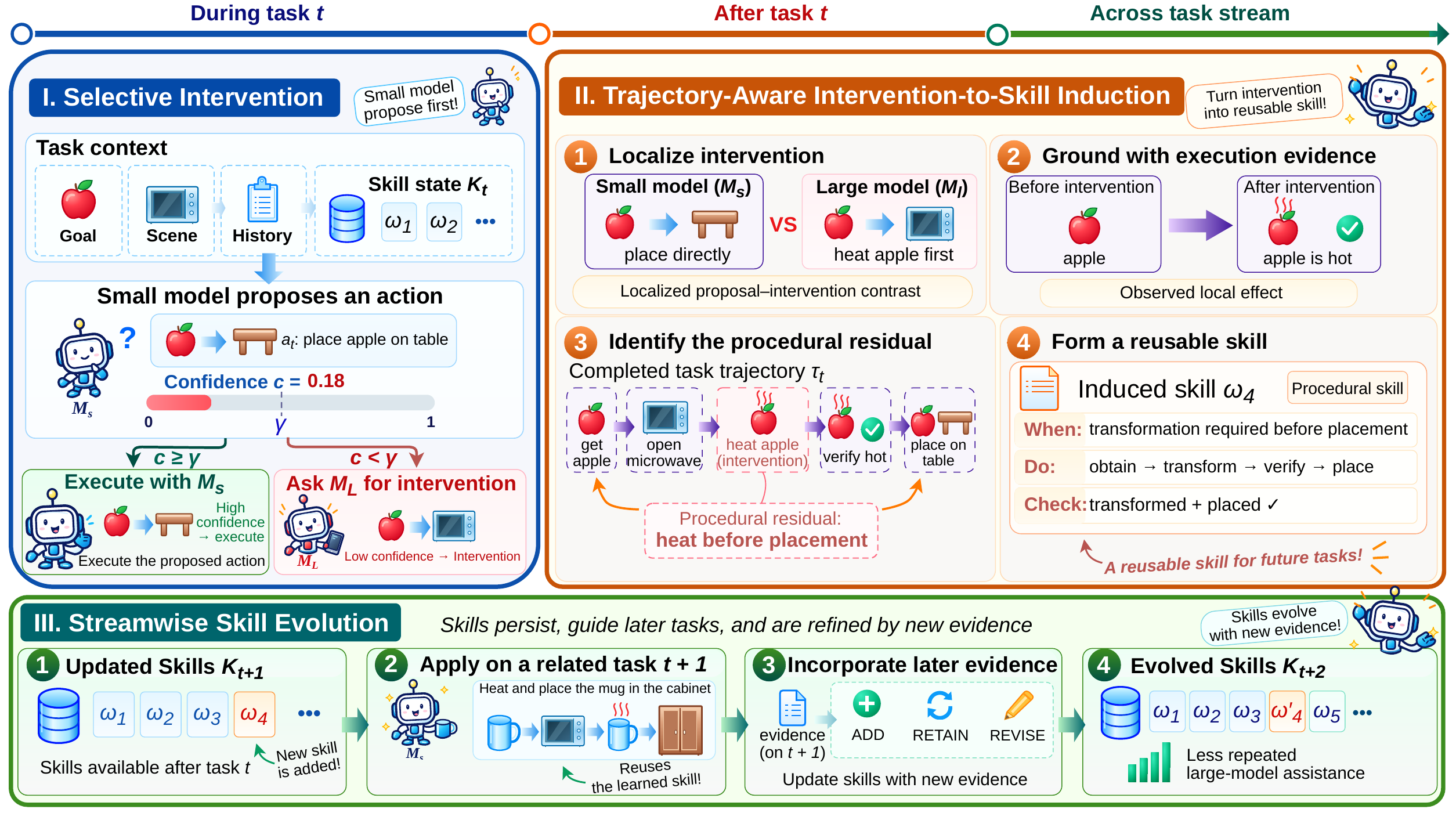}
    \caption{
    \textbf{Overview of Intervention-to-Skill (I2S).}
    Selective intervention identifies decisions that benefit from stronger
    assistance. Execution evidence grounds the local effect of an intervention,
    while trajectory context reveals the reusable procedural relation behind
    it. The resulting skill enters the reusable skill state and can be reused
    or refined on later tasks.
    }
    \label{fig:i2s_framework}
\end{figure}

Intervention-to-Skill (I2S) turns selectively acquired large-model assistance
into reusable skills that can improve future collaboration. Figure~\ref{fig:i2s_framework} illustrates three I2S stages. During a task,
action-conditioned selective intervention identifies small-model proposals
that require stronger assistance. After task completion, trajectory-aware skill
induction extracts the reusable procedural relation exposed by supported
interventions. Across tasks, streamwise skill evolution carries the resulting
skills forward and updates them as new evidence becomes available. Both acting
models remain fixed during deployment, while accumulated skill state
changes the effective small-model policy.

\suppressfloats[t]

\subsection{Action-Conditioned Selective Intervention}
\label{sec:selective_intervention}

At decision step $j$ of task $t$, let
\[
u_{t,j}=(x_t,o_{t,j},h_{t,j},K_t)
\]
denote the visible decision context. The small model first proposes
$a^s_{t,j}\sim M_s(\cdot\mid u_{t,j})$. I2S evaluates the confidence of this
specific proposal before deciding whether stronger assistance is required.

A lightweight confidence adapter is trained before deployment on disjoint
small-model rollouts with \texttt{CONFIDENT} and \texttt{UNCERTAIN} labels
derived from localized environment evidence. The adapter assigns the
proposal confidence score
\[
c_{t,j}
=
p_{\phi}
\bigl(
\texttt{CONFIDENT}
\mid
u_{t,j},a^s_{t,j}
\bigr).
\]
Deployment uses the fixed threshold $\gamma=0.99$. Large-model assistance is
triggered when proposal confidence falls below this threshold or when an
execution-side recovery condition is observed
\begin{equation}
d_{t,j}
=
\mathbb I
\left[
c_{t,j}<\gamma
\;\lor\;
f_{t,j}=1
\right],
\label{eq:intervention}
\end{equation}
where $f_{t,j}$ summarizes observable recovery signals. When $d_{t,j}=0$, the
small-model proposal is executed. When $d_{t,j}=1$, the large model receives
the current visible context and returns an intervention action
$a^l_{t,j}$. Appendix~\ref{app:method_details} details confidence calibration, scoring, and the controller.

The proposal-first design also localizes the procedural gap exposed by an
intervention. The pair $(a^s_{t,j},a^l_{t,j})$ identifies the decision opportunity at which stronger assistance is requested and records whether the intervention confirms or changes the small-model proposal. For pre-execution
interventions, the small-model proposal serves as a localization signal, while
the executed large-model action and resulting environment transition provide
the observable evidence used for skill induction.

\subsection{Trajectory-Aware Intervention-to-Skill Induction}
\label{sec:skill_induction}

An intervention can reveal reusable procedural structure beyond the action that
resolves the current decision. I2S combines three information sources. The small-model proposal and intervention action localize the relevant decision opportunity,
execution feedback establishes the effect of the executed assistance, and the
completed trajectory places that effect within the surrounding task procedure.

After executing $a^l_{t,j}$, I2S records an intervention anchor
\begin{equation}
e_{t,j}
=
\bigl(
u_{t,j},
a^s_{t,j},
a^l_{t,j},
\xi_{t,j}
\bigr),
\label{eq:intervention_anchor}
\end{equation}
where $\xi_{t,j}$ records the observed local effect of the executed
intervention. An anchor becomes eligible for induction when the intervention
produces a recognized environment transition. Recovery anchors may additionally
include an executed small-model failure from the same decision opportunity.
Let $\widetilde E_t$ denote the eligible anchors collected during task $t$.

The completed trajectory $\tau_t$ supplies the context needed to interpret
these local effects. Earlier states can identify prerequisites that hold before
an intervention, while later states can reveal ordering relations and
verification conditions associated with its outcome. Intervention evidence
determines what happened locally, and the trajectory places
that event within a reusable procedure.

We call the reusable missing relation exposed by this evidence a
\emph{procedural residual}. A residual may encode a prerequisite, an ordering
dependency, a verification condition, or a recovery relation. I2S abstracts
source-specific entities into semantic roles and represents the resulting
procedure as
\begin{equation}
\omega
=
\left\langle
I_{\omega},
P_{\omega},
O_{\omega}
\right\rangle,
\label{eq:skill}
\end{equation}
where $I_{\omega}$ specifies observable applicability, $P_{\omega}$ specifies
an ordered semantic procedure, and $O_{\omega}$ specifies the expected local
outcome and its verification. The resulting skill captures the reusable
subprocedure supported by the intervention while abstracting away
source-specific details.

After task completion, I2S induces a candidate update from the completed
trajectory, eligible anchors, and current skill state
\begin{equation}
\Omega_t
=
\operatorname{Induce}
\bigl(
\tau_t,
\widetilde E_t,
K_t
\bigr).
\label{eq:skill_induction}
\end{equation}
Candidate applicability conditions, semantic operations, role bindings, and
outcome checks are validated against their cited intervention evidence before
admission. This grounding keeps newly acquired skills tied to
observed execution effects while allowing trajectory context to recover the
reusable relation connecting them. The full evidence representation, skill
schema, induction procedure, and admission rules are provided in
Appendix~\ref{app:method_details}.

\subsection{Streamwise Skill Evolution}
\label{sec:skill_evolution}

Skills remain available beyond their source task. At the
start of each task, the active portion of $K_t$ is supplied to the small-model
path. The actor checks observable applicability and binds semantic roles to
the current task before using a skill. Within each task, this state is
fixed (Section~\ref{sec:evolving_collaboration}).

After each task, new evidence can update the skills available to subsequent tasks
\begin{equation}
K_{t+1}
=
\operatorname{Update}_{\mathrm{I2S}}
\bigl(
K_t,
\Omega_t
\bigr).
\label{eq:skill_update}
\end{equation}
An admitted update has three possible outcomes. \textsc{Add} introduces a
skill for a procedural residual not yet represented in the state.
\textsc{Retain} preserves an existing skill when the new evidence supports
content already represented. \textsc{Revise} updates the evidence-implicated
fields of an existing skill while preserving compatible procedural structure.

This update process closes the I2S loop. Selective intervention identifies
where stronger capability is needed. Trajectory-aware induction converts
supported assistance into reusable procedural knowledge. Streamwise evolution
then makes that knowledge available to later decisions and incorporates new
evidence as deployment continues. Collaboration can therefore evolve through
earlier assistance while the parameters of both acting models remain fixed.

%% file: 05_experiments.tex
\section{Experiments}
\label{sec:experiments}
\raggedbottom
\setlength{\intextsep}{6pt plus 1pt minus 1pt}
\setlength{\abovecaptionskip}{6pt}
\setlength{\textfloatsep}{8pt plus 2pt minus 2pt}
\setlength{\floatsep}{8pt plus 2pt minus 2pt}

\subsection{Experimental Setup}
\label{sec:experimental_setup}

\paragraph{Benchmarks and models.}
We evaluate I2S on ALFWorld, WebShop, and ScienceWorld. Qwen3-8B serves as
the small actor and is paired separately with Qwen3-32B,
DeepSeek-V4-Flash, and Gemini-2.5-Flash as the large-model backend.
Evaluation follows ordered deployment streams in which the skill state
persists across related tasks while the acting model parameters remain
fixed. Full task construction, model configurations, and interaction
budgets are provided in Appendix~\ref{app:experimental_protocol}.

\paragraph{Comparisons and token accounting.}
We compare I2S with Small-Only and Large-Only as capacity endpoints,
AutoMix as a routing baseline, and ExpeL, Cheatsheet, and SkillGen as
persistent experience or skill baselines. All methods use matched task
sets and task orders within each backend. Task quality follows the native
benchmark metric. We measure complete-stream weighted token usage as
$W=L+0.25S$, where $L$ and $S$ are charged large-model and small-model
output tokens. The small-model weight of $0.25$ follows the 8B-to-32B
model-size ratio of the local Qwen pair and is kept fixed across all
settings as a common normalization. The accounting includes model calls
used for action generation, confidence assessment, large-model
assistance, and cross-task skill updates. Baseline adaptations and
accounting details are given in
Appendices~\ref{app:baseline_adaptations} and~\ref{app:measurement}.

\paragraph{Research questions.}
Evaluation addresses four questions.
\textbf{RQ1.} How does I2S affect task quality and complete-stream
weighted token usage?
\textbf{RQ2.} How does small--large collaboration change as skills accumulate over deployment?
\textbf{RQ3.} Do acquired procedural skills persist and enter later
small-model decisions?
\textbf{RQ4.} Which intervention and skill mechanisms support evolving
collaboration?

\subsection{Overall Performance and Token Usage}
\label{sec:overall_results}

\begin{table}[!htb]
\centering
\caption{\textbf{Task quality and complete-stream weighted token usage.}
Seven methods share task sets and order within each backend.
$L$, $S$, and $W$ are reported in thousands of output tokens per task.}
\label{tab:overall_results}
\begingroup
\fontsize{8.2}{9.2}\selectfont
\setlength{\tabcolsep}{1.5pt}
\renewcommand{\arraystretch}{1.00}
\edef\IISMethodHeaderRaise{\the\dimexpr(\baselineskip+\aboverulesep+\belowrulesep+\cmidrulewidth)/2\relax}
\begin{tabular*}{\linewidth}{@{\extracolsep{\fill}}l*{12}{r}@{}}
\toprule
& \multicolumn{4}{c}{ALFWorld} & \multicolumn{4}{c}{WebShop} & \multicolumn{4}{c}{ScienceWorld} \\
\cmidrule(lr){2-5}\cmidrule(lr){6-9}\cmidrule(lr){10-13}
\raisebox{\IISMethodHeaderRaise}[0pt][0pt]{Method} & Score$\uparrow$ & L$\downarrow$ & S$\downarrow$ & W$\downarrow$ & Score$\uparrow$ & L$\downarrow$ & S$\downarrow$ & W$\downarrow$ & Score$\uparrow$ & L$\downarrow$ & S$\downarrow$ & W$\downarrow$ \\
\midrule
\multicolumn{13}{c}{\cellcolor{groupgray}\textit{Qwen3-8B + Qwen3-32B}} \\
Small-Only & 67.9 & 0.0 & 34.4 & 8.6 & 56.3 & 0.0 & 5.4 & 1.4 & 46.5 & 0.0 & 36.7 & 9.2 \\
Large-Only & 85.1 & 13.7 & 0.0 & 13.7 & 57.9 & 3.4 & 0.0 & 3.4 & 60.3 & 11.5 & 0.0 & 11.5 \\
AutoMix & 76.9 & 6.1 & 31.6 & 14.0 & 54.6 & 2.1 & 7.1 & \underline{3.9} & 58.0 & 7.9 & 26.2 & \underline{14.4} \\
ExpeL & \underline{89.6} & 5.1 & 23.5 & \underline{11.0} & 54.0 & 3.0 & 8.8 & 5.2 & 46.8 & 8.7 & 30.8 & 16.4 \\
Cheatsheet & 79.9 & 7.2 & 31.0 & 14.9 & 47.6 & 4.5 & 10.2 & 7.1 & 56.1 & 10.5 & 35.0 & 19.2 \\
SkillGen & 82.8 & 6.4 & 33.0 & 14.7 & \underline{60.8} & 2.8 & 9.1 & 5.1 & \underline{62.3} & 10.1 & 28.5 & 17.3 \\
\textbf{I2S} & \textbf{90.3} & 5.0 & 13.6 & \textbf{8.3} & \textbf{64.1} & 1.3 & 3.2 & \textbf{2.1} & \textbf{73.9} & 8.9 & 8.1 & \textbf{10.9} \\
\midrule
\multicolumn{13}{c}{\cellcolor{groupgray}\textit{Qwen3-8B + DeepSeek-V4-Flash}} \\
Small-Only & 67.9 & 0.0 & 36.7 & 9.2 & 56.3 & 0.0 & 4.5 & 1.1 & 51.9 & 0.0 & 32.7 & 8.2 \\
Large-Only & 98.5 & 7.1 & 0.0 & 7.1 & 71.1 & 3.1 & 0.0 & 3.1 & 87.0 & 29.0 & 0.0 & 29.0 \\
AutoMix & 94.0 & 6.0 & 17.6 & 10.4 & 67.5 & 1.9 & 6.5 & \textbf{3.5} & 72.2 & 22.1 & 20.5 & 27.2 \\
ExpeL & \underline{99.3} & 2.9 & 14.6 & \underline{6.5} & 67.0 & 3.8 & 6.5 & \underline{5.4} & 87.6 & 12.3 & 12.6 & \underline{15.5} \\
Cheatsheet & \textbf{100.0} & 7.4 & 11.3 & 10.2 & 69.8 & 9.3 & 6.7 & 11.0 & 83.6 & 8.8 & 8.3 & \textbf{10.9} \\
SkillGen & 97.8 & 5.1 & 17.3 & 9.4 & \underline{69.9} & 4.6 & 9.7 & 7.0 & \underline{87.8} & 19.6 & 18.5 & 24.3 \\
\textbf{I2S} & \textbf{100.0} & 3.8 & 9.1 & \textbf{6.0} & \textbf{75.2} & 5.9 & 2.8 & 6.5 & \textbf{91.0} & 30.1 & 6.0 & 31.6 \\
\midrule
\multicolumn{13}{c}{\cellcolor{groupgray}\textit{Qwen3-8B + Gemini-2.5-Flash}} \\
Small-Only & 70.9 & 0.0 & 33.3 & 8.3 & 56.6 & 0.0 & 4.9 & 1.2 & 49.5 & 0.0 & 34.7 & 8.7 \\
Large-Only & 85.8 & 1.1 & 0.0 & 1.1 & 66.8 & 0.3 & 0.0 & 0.3 & 53.5 & 1.1 & 0.0 & 1.1 \\
AutoMix & 84.3 & 0.5 & 26.6 & 7.1 & 65.1 & 0.2 & 6.1 & \underline{1.7} & 57.5 & 0.5 & 21.7 & \underline{6.0} \\
ExpeL & 82.1 & 0.6 & 28.1 & 7.7 & \underline{67.7} & 0.2 & 6.1 & 1.7 & 61.9 & 0.6 & 26.6 & 7.2 \\
Cheatsheet & \underline{87.3} & 0.5 & 23.4 & \underline{6.3} & 64.0 & 0.4 & 7.1 & 2.1 & \underline{62.5} & 0.7 & 24.7 & 6.9 \\
SkillGen & 85.8 & 1.0 & 35.3 & 9.8 & \underline{67.7} & 0.5 & 8.7 & 2.7 & 56.2 & 1.0 & 27.5 & 7.8 \\
\textbf{I2S} & \textbf{94.0} & 0.8 & 11.3 & \textbf{3.6} & \textbf{75.5} & 0.5 & 2.6 & \textbf{1.1} & \textbf{83.3} & 1.2 & 11.3 & \textbf{4.0} \\
\bottomrule
\end{tabular*}
\endgroup
{}
\end{table}

\textbf{I2S consistently improves task quality across collaboration
settings.}
Table~\ref{tab:overall_results} shows that I2S achieves the highest
or tied-highest score in all nine benchmark--backend settings.
The gains are substantial in several cases. With Qwen3-32B on
ScienceWorld, I2S reaches 73.9 compared with 58.0 for AutoMix and 62.3
for SkillGen. With Gemini-2.5-Flash, the corresponding scores are 83.3,
57.5, and 56.2. These results show that persistent skill acquisition
improves the effective collaboration policy across different large-model
backends.

\begin{figure}[!htb]
\centering
\includegraphics[width=\linewidth]
{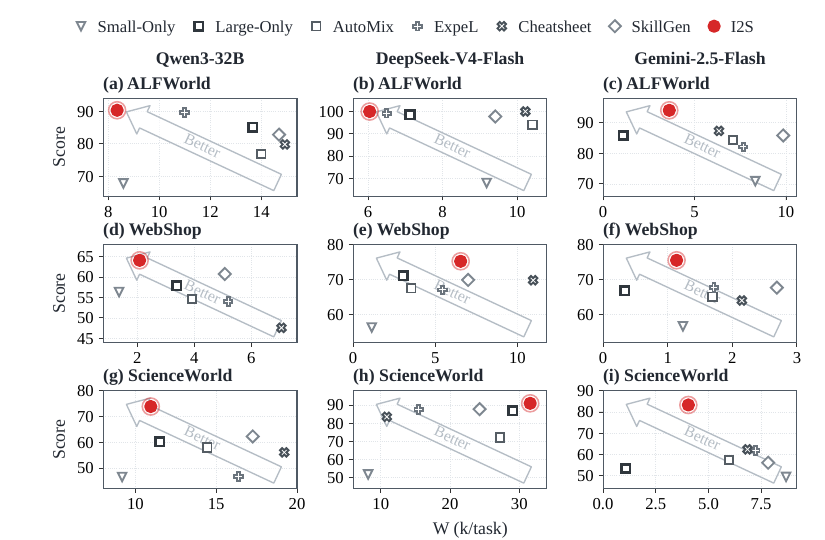}
\caption{\textbf{Quality and weighted token usage.}
Each panel compares the seven methods under one benchmark and large-model
backend. Score retains the native benchmark metric and $W$ denotes
complete-stream weighted output tokens per task in thousands. Red rings
identify I2S and arrows indicate the direction of higher quality and
lower token usage.}
\label{i2sasset:rq1_quality_cost}
\par\vspace{\floatsep}
\centering
\includegraphics[width=\linewidth]
{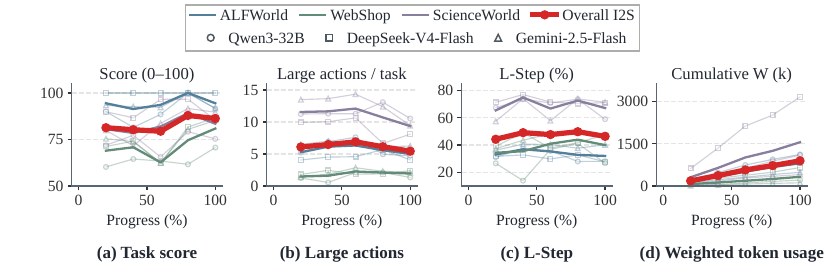}
\caption{
\textbf{The performance analysis on I2S over the deployment stream.}
Faint lines represent
individual benchmark--backend settings, medium lines average the three
large-model backends within each benchmark, and the thick red line averages
all nine settings.
}
\label{fig:collaboration_evolution}
\label{fig:rq2_i2s_stratum_evolution}
\label{i2sasset:rq2_i2s_stratum_evolution}
\end{figure}

\textbf{The quality gains are usually accompanied by lower weighted token
usage.}
Figure~\ref{i2sasset:rq1_quality_cost} compares task quality and $W$
jointly. Relative to AutoMix, I2S uses fewer weighted tokens in seven of nine settings while achieving higher task quality in all nine. Relative
to SkillGen, I2S uses fewer weighted tokens
in eight of nine settings while again improving task quality in all nine. AutoMix captures
selective routing, while
SkillGen uses persistent skills with a different
acquisition mechanism. Improvements over both comparators support
combining selective large-model intervention with reusable
skills. Appendix~\ref{app:results_rq1} details
token composition and interaction statistics.

\subsection{Evolution Across Deployment}
\label{sec:streamwise_evolution}

\textbf{Collaboration shifts toward higher task quality with less large-model
involvement as deployment progresses.}
Figure~\ref{fig:collaboration_evolution} tracks I2S as skills
accumulate across the task stream. At the aggregate level, later windows reach
higher task scores while both large actions per task and L-Step decline from
their midstream levels. The same broad pattern appears across the benchmark
averages, although individual benchmark--backend trajectories retain their own
variation. The collaboration policy evolves over deployment as reusable skills
accumulate, allowing a larger rate of the interaction to be carried by the
small-model path while maintaining or improving task quality.

\textbf{The changing division of labor is central to streamwise
adaptation.}
Because both acting models remain fixed during deployment, this shift
is driven by skills acquired earlier in the stream and supplied to later small-model
decisions. Earlier large-model interventions can therefore alter the operating
point of future collaboration by contributing reusable skills. This turns selective assistance from a repeated per-task
allocation decision into a cumulative adaptation process across the deployment
stream. Appendix~\ref{app:measurement} details the temporal aggregation and token accounting for
Figure~\ref{fig:collaboration_evolution}.

\subsection{Persistent Skill Reuse}
\label{sec:persistent_state}

\begin{figure}[!htb]
\centering
\includegraphics[width=\linewidth]{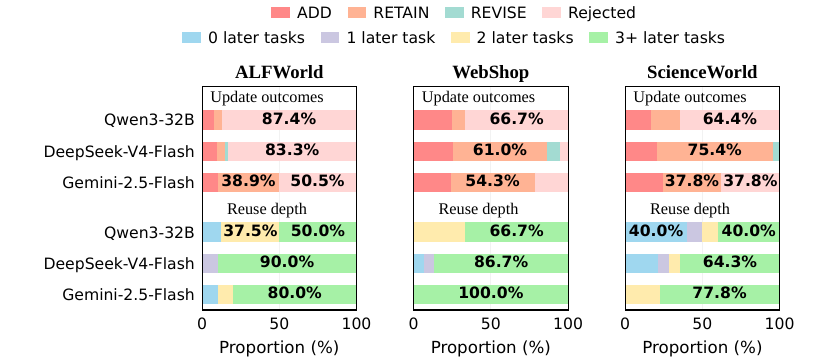}
\caption{
\textbf{Statistics of skill-state updates and cross-task reuse.}
Upper bars show the distribution of candidate skill updates across
\textsc{Add}, \textsc{Retain}, \textsc{Revise}, and rejection outcomes.
Lower bars show the reuse depth of admitted skills.
Columns correspond to the three benchmark environments, and rows correspond
to the three large-model backends.
}
\label{i2sasset:skill_lifecycle}
\end{figure}

\textbf{Procedural skills persist beyond the intervention that created them
and are reused across later tasks.}
Figure~\ref{i2sasset:skill_lifecycle} shows that the skill state continues to
evolve through \textsc{Add}, \textsc{Retain}, and \textsc{Revise} updates
throughout deployment. More importantly, admitted skills are repeatedly
referenced after their source task, often across multiple later tasks. Repeated later
references show that admitted skills function as reusable procedural knowledge across
tasks. This persistence makes
earlier large-model assistance available to the small-model path as
deployment progresses.

\textbf{Reused skills enter later autonomous small-model decisions.}
Across the main evaluation streams, 675 of 856 later skill-citing decisions
are executed by the small model without large-model takeover. Among these
executions, 519 receive a native environment acknowledgement aligned with the
cited skill operation and expected outcome. Acquired skills are thus retrieved, used in executed
small-model actions.
Benchmark-level reuse patterns appear in
Appendix~\ref{app:results_rq3}, with representative skill acquisition,
revision, and cross-task reuse trajectories in
Appendix~\ref{app:skill_evolution_cases}.

\subsection{Mechanism Analysis}
\label{sec:mechanism_analysis}

\begin{figure}[!htb]
\centering
\includegraphics[width=\linewidth]
{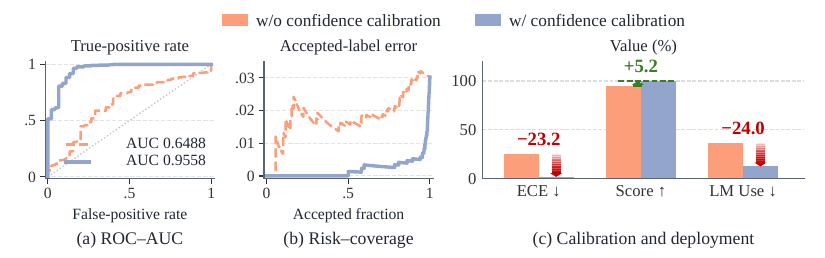}
\caption{\textbf{Confidence calibration and deployment behavior.}
All panels use the matched ALFWorld configuration with Qwen3-8B and
DeepSeek-V4-Flash. Panels (a) and (b) evaluate proposal confidence. Panel (c) reports calibration error,
task score, and large-model use.}
\label{fig:confidence_ablation}
\end{figure}

\textbf{Confidence calibration sharply improves proposal-level action
assessment.}
Figure~\ref{fig:confidence_ablation} shows that the calibrated scorer better separates supported and unsupported small-model proposals. ROC--AUC increases from 0.6488 to 0.9558, while ECE~\citep{guo2017calibration} decreases
from 24.88\% to 1.63\%. The risk--coverage curve~\citep{geifman2017selective} shows the same improvement
across acceptance levels, allowing a larger fraction of small-model proposals
to be accepted at low error. Calibrated proposal confidence thus better informs
when large-model intervention is needed.

\textbf{Confidence calibration improves task quality while reducing
large-model intervention.}
Across the full matched ALFWorld deployment, calibration increases task score
by 5.22 percentage points while reducing LM Use by 24.01 percentage points.
Confidence calibration therefore improves the intervention signal and changes the resulting division of labor between the two
models. Appendix~\ref{app:results_rq4} reports the corresponding matched
ablation and token breakdown. Together with the persistent reuse results in
Section~\ref{sec:persistent_state}, these findings identify two complementary
mechanisms behind I2S. Confidence calibration provides the signal for deciding when stronger
assistance is needed, while persistent skills carry useful information
from that assistance into future decisions.

%% file: 06_conclusion.tex
\section{Conclusion}
\label{sec:conclusion}

We study small--large language model collaboration as a process that can evolve
through its own past assistance. I2S converts execution-supported
large-model interventions into reusable skills, allowing knowledge
acquired during one task to influence later small-model decisions while the
acting models remain fixed. Across three interactive environments and multiple
large-model backends, I2S achieves strong task quality and efficiency, while
deployment trajectories show a broader shift toward higher task scores and
less large-model involvement as skills accumulate. Acquired skills
persist across tasks and enter later small-model actions, while confidence calibration helps determine when stronger assistance is still needed.
Together, these results move small--large collaboration beyond repeated model
allocation toward cumulative adaptation, where past interventions reshape the
future division of labor between models.

%% file: 07_ai_use.tex
\section*{Ethics Statement}

This work studies the efficiency and adaptation of small--large language model
collaboration in established interactive benchmarks. The experiments use
pretrained language models and benchmark environments and do not involve a
human-subject study or the collection of new personal data. The proposed
method changes how model assistance is allocated and reused during deployment,
while the underlying acting models remain fixed.

\section*{Reproducibility Statement}

We provide detailed experimental and implementation information to support
reproducibility. Appendix~\ref{app:method_details} specifies confidence calibration, intervention
evidence, skill induction, state updates, and the complete I2S procedure.
Appendix~\ref{app:experimental_protocol} describes the benchmark streams, model configurations, interaction
budgets, baseline adaptations, evaluation metrics, and complete-stream token
accounting. Appendix~\ref{app:experimental_results} reports additional results, skill-reuse analyses,
representative skill-evolution cases, and mechanism ablations, while
Appendix~\ref{app:prompts} provides the runtime prompt templates, benchmark-specific
interfaces, and output schemas used in the experiments. Within each
large-model backend, all compared methods use matched task identities and task
orders. The code is available in our \href{\CodeRepository}{repository}.

\section*{AI Use Statement}

Generative AI tools were used to assist with language polishing, manuscript
editing, coding implementation, and the preparation of figures and tables.
All AI-assisted material was reviewed and incorporated by the authors, who
retain full responsibility for the technical content and final presentation
of the paper.

%% file: appendix_A_method_details.tex
\begingroup %
\input{appendix_style}

\section{Method Details}
\label{app:method_details}

This appendix expands the I2S framework in Section~\ref{sec:i2s} into its
training, execution, induction, and state-update procedures. For task $t$,
$\tau_t$ denotes the completed visible trajectory, $\widetilde E_t$ the
eligible intervention anchors, and $K_t$ the skill state supplied at task
start. Algorithms~\ref{alg:i2s} and~\ref{alg:i2s_admission} summarize the
complete streamwise procedure.

\subsection{Confidence Calibration for Selective Intervention}
\label{app:reliability}
\label{app:confidence_details}
\label{app:execution}

\paragraph{Proposal confidence.}
The confidence scorer estimates whether a proposed small-model action is a
supported next step under the current visible decision context. Each
calibration example is $(u_i,a_i^s,z_i)$, where $u_i$ contains the task,
observation, admissible actions, interaction history, and supplied skill
state, and
$z_i\in\{\texttt{CONFIDENT},\texttt{UNCERTAIN}\}$.
\texttt{CONFIDENT} examples come from locally supported actions on successful
trajectories. \texttt{UNCERTAIN} examples come from explicit execution
failures and localized recovery events. The calibration set retains decisions
with unambiguous local evidence.

The adapter is trained on 564 examples from 60 ALFWorld~\citep{shridhar2021alfworld} tasks and validated on
513 examples from 26 disjoint tasks. Training updates the LoRA~\citep{hu2022lora} parameters of
Qwen3-8B~\citep{qwen3technicalreport} and keeps the actor backbone fixed. The resulting adapter is then used
for proposal assessment on all three evaluation environments. The training
objective is
\begin{equation}
\mathcal L_{\mathrm{conf}}
=
-\frac{1}{N}
\sum_{i=1}^{N}
\log p_{\phi}
\bigl(z_i\mid u_i,a_i^s\bigr).
\label{eq:app_reliability_loss}
\end{equation}
Inverse-frequency class weights are normalized to unit mean sample weight.
Table~\ref{tab:reliability_config} gives the optimization configuration.

\begin{AppTable}[.96]
\AppTableCaption{tab:reliability_config}{Confidence adapter training configuration.}
\begin{AppHalfTable}
\begin{tabular}{L{\dimexpr.56\linewidth-2\tabcolsep\relax}
                R{\dimexpr.44\linewidth-2\tabcolsep\relax}}
\toprule
\multicolumn{2}{l}{\textbf{Model and training input}}\\
\midrule
Backbone & Qwen3-8B\\
Target modules & $q_{\rm proj},v_{\rm proj}$\\
Rank / scale & 8 / 16\\
Dropout & 0.05\\
Precision & bfloat16\\
Input limit & 8,192 tokens\\
Random seed & 7,311\\
\bottomrule
\end{tabular}
\end{AppHalfTable}\hfill%
\begin{AppHalfTable}
\begin{tabular}{L{\dimexpr.64\linewidth-2\tabcolsep\relax}
                R{\dimexpr.36\linewidth-2\tabcolsep\relax}}
\toprule
\multicolumn{2}{l}{\textbf{Optimization}}\\
\midrule
Optimizer & AdamW\\
Learning rate & $10^{-4}$\\
Weight decay & 0.01\\
Gradient clipping & 1.0\\
Gradient accumulation & 4\\
Microbatch decisions & 1\\
Epochs / checkpoint & 3 / final\\
\bottomrule
\end{tabular}
\end{AppHalfTable}
\end{AppTable}

The deployment input limits and fixed confidence threshold are specified in
Appendix~\ref{app:frozen_configurations}, and the exact request templates are
given in Appendix~\ref{app:prompts}.

\paragraph{Confidence scoring and intervention.}
At deployment, the scorer evaluates the complete
\texttt{CONFIDENT} and \texttt{UNCERTAIN} label sequences. Let
\[
\ell^+
=
\log p_{\phi}
\bigl(
\texttt{CONFIDENT}\mid u,a^s
\bigr),
\qquad
\ell^-
=
\log p_{\phi}
\bigl(
\texttt{UNCERTAIN}\mid u,a^s
\bigr).
\]
The normalized proposal confidence score is
\begin{equation}
c
=
\frac{\exp(\ell^+)}
{\exp(\ell^+)+\exp(\ell^-)}.
\label{eq:app_confidence}
\end{equation}

Each decision begins with a small-model proposal. Proposals with
$c_{t,j}\geq\gamma$ continue on the small-model path. Lower confidence or a
parsing failure triggers large-model assistance while intervention budget
remains. Execution feedback can also trigger recovery from the latest visible
state. ALFWorld additionally uses a non-progress check based on recurring
observation, action, and admissible-action sets, while goal-directed returns
to a known source or destination remain permissible.

A large-model intervention may execute a bounded continuation from the
triggering decision opportunity. The benchmark-specific intervention limits are specified in Appendix~\ref{app:action_budgets}. Throughout execution, the controller
records the visible context, proposed and executed actions, environment
feedback, and declared skill references.

\subsection{Intervention Evidence and Skill Induction}
\label{app:anchors}
\label{app:induction}

\paragraph{Intervention anchors.}
I2S grounds skill acquisition in observed action--environment transitions. An
eligible intervention anchor links an executed large-model action to a
recognized change in the visible environment. Recovery anchors additionally
connect a localized small-model failure with the supported intervention that
follows at the same decision opportunity.

The recognized effects follow the native feedback of each benchmark.
ALFWorld provides navigation, opening and closing, acquisition, placement, and
object-transformation signals. WebShop~\citep{yao2022webshop} provides search results, product-page
access, and acknowledgements of selected options. ScienceWorld~\citep{wang2022scienceworld} provides room
arrival, container access, content revelation, and device activation. Each
anchor records the executed operation, visible role bindings, and observed
local outcome used by the induction procedure.

\paragraph{Procedural residual induction.}
After task completion, I2S combines the eligible anchors
$\widetilde E_t$, completed trajectory $\tau_t$, and current skill state $K_t$
to produce
\begin{equation}
\Omega_t
=
\operatorname{Induce}
\bigl(
\tau_t,
\widetilde E_t,
K_t
\bigr).
\label{eq:app_induction}
\end{equation}
Repeated trajectory fragments are represented
through a shared lossless reference pool, preserving their original content
within the request budget.

The anchors establish the local effect of stronger assistance, while the
completed trajectory supplies the task stage, entity bindings, and observed
ordering needed to interpret that effect procedurally. The inducer identifies
the corresponding \emph{procedural residual}, such as a prerequisite, ordering
dependency, verification condition, or recovery relation. Multiple compatible
anchors can jointly support a partial procedure when they establish a
consistent semantic relation.

\paragraph{Role abstraction and skill representation.}
I2S abstracts source-specific entities into semantic roles that can be rebound
on later tasks. Each induced skill has the form
\begin{equation}
\omega
=
\left\langle
I_{\omega},
P_{\omega},
O_{\omega}
\right\rangle,
\label{eq:app_skill}
\end{equation}
where $I_{\omega}$ specifies observable applicability,
$P_{\omega}$ specifies an ordered semantic procedure, and
$O_{\omega}$ specifies the expected local outcome and its verification.
Each skill also carries a stable identity, content version, supporting
anchors, and guarded fallback information. During execution, the actor binds
semantic roles to the current task and realizes the next applicable operation
through benchmark-native actions.

\paragraph{Evidence-grounded admission.}
Admission verifies that the proposed applicability conditions, role bindings,
semantic operations, expected outcomes, and revision scope are supported by
the cited anchors. A supported residual that is new to the state produces
\textsc{Add}. New evidence for existing content produces \textsc{Retain}, and
evidence that refines an existing skill produces \textsc{Revise}. Prompt excerpts
and the actor output interface are provided
in Appendix~\ref{app:prompts}.

\subsection{Skill State and Streamwise Evolution}
\label{app:state_updates}
\label{app:skill_management}

The skill state tracks each skill's stable identity and current
evidence-supported version. \textsc{Add} creates a new skill identity.
\textsc{Retain} preserves the current content and attaches additional support.
\textsc{Revise} records an updated content version under the same identity.

Capacity limits are specified in Appendix~\ref{app:frozen_configurations}. When the active-state limit is reached, older cards leave the
supplied context first. Their identities, versions, and supporting evidence
remain part of the recorded skill history.

At task start, the active cards are copied into a fixed task-local snapshot.
The actor checks observable applicability, binds semantic roles to the current
task, and records the identity and version of any skill that informs its
action. The same snapshot is used throughout the task. Post-task skill
induction incorporates newly collected evidence into the state supplied to task
$t+1$.

\subsection{Complete I2S Procedure}
\label{app:i2s_algorithm}

Algorithm~\ref{alg:i2s} summarizes streamwise execution under a fixed
task-start skill snapshot. Algorithm~\ref{alg:i2s_admission} summarizes
post-task induction, evidence validation, and state update.

\begin{AppAlgorithm}{alg:i2s}{Intervention-to-Skill over an ordered task stream}
\AppInputs{Ordered tasks $x_{1:T}$; fixed models $M_s,M_l$; confidence scorer $C_{\phi}$; threshold $\gamma$; action limits.}{External skill states $K_1,\ldots,K_{T+1}$ and recorded interactions.}
\begin{tabular}{@{}r@{\hspace{8pt}}L{\dimexpr\linewidth-20pt\relax}@{}}
\AppLine{0}{$K_1\gets\varnothing$}
\AppLine{0}{\textbf{for} $t=1,\ldots,T$ \textbf{do}}
\AppLine{1}{$\bar K\gets\AppCall{Snapshot}(K_t)$; $\tau_t\gets\varnothing$; $\widetilde E_t\gets\varnothing$}
\AppLine{1}{$s\gets\AppCall{Reset}(x_t)$; initialize the action-budget ledger $b$}
\AppLine{1}{\textbf{while} task $t$ is active and its environment budget remains \textbf{do}}
\AppLine{2}{$u\gets\AppCall{Context}(x_t,s,\bar K,\tau_t)$}
\AppLine{2}{$a^s\gets\AppCall{ParseAction}(M_s(u))$}
\AppLine{2}{$g\gets(a^s=\bot)\ \textbf{or}\ [C_{\phi}(u,a^s)<\gamma]$}
\AppLine{2}{\textbf{if} $g$ and the large-model task budget remains \textbf{then}}
\AppLine{3}{$\chi\gets\AppCall{Intervene}(M_l,u,b)$}
\AppLine{2}{\textbf{else}}
\AppLine{3}{$\chi\gets\AppCall{ExecuteOrStop}(a^s,b)$}
\AppLine{3}{\textbf{if} $\AppCall{RecoveryTriggered}(\chi)$ and assistance remains \textbf{then}}
\AppLine{4}{$\chi\gets\chi\mathbin{\Vert}\AppCall{Recover}(M_l,x_t,\bar K,\tau_t\mathbin{\Vert}\chi,b)$}
\AppLine{3}{\textbf{end if}}
\AppLine{2}{\textbf{end if}}
\AppLine{2}{$\tau_t\gets\tau_t\mathbin{\Vert}\chi$; $s\gets\AppCall{LastVisibleState}(\chi)$}
\AppLine{2}{$\widetilde E_t\gets\widetilde E_t\cup\AppCall{EligibleAnchors}(\chi)$}
\AppLine{2}{Record the proposal, declared skill references, and all model-call usage}
\AppLine{1}{\textbf{end while}}
\AppLine{1}{$K_{t+1}\gets\AppCall{AdmitUpdate}(\tau_t,\widetilde E_t,K_t)$}
\AppLine{0}{\textbf{end for}}
\AppLine{0}{\textbf{return} $K_{1:T+1}$ and the recorded interactions}
\end{tabular}
\end{AppAlgorithm}

\vspace{1pt}

\begin{AppAlgorithm}{alg:i2s_admission}{\textsc{AdmitUpdate}: induction and state admission}
\AppInputs{Trajectory $\tau$; eligible anchors $E$; state $K$; fixed inducer $M_l$; induction limits.}{Skill state available to the next task.}
\begin{tabular}{@{}r@{\hspace{8pt}}L{\dimexpr\linewidth-20pt\relax}@{}}
\AppLine{0}{\textbf{if} $E=\varnothing$ \textbf{then return} $K$}
\AppLine{0}{$q\gets\AppCall{PackLosslessly}(\AppCall{Visible}(\tau),E,\AppCall{Active}(K))$}
\AppLine{0}{\textbf{if} the complete request $q$ exceeds its input budget \textbf{then return} $K$}
\AppLine{0}{$\Omega\gets\AppCall{Induce}(M_l,q)$; charge the request to its source task}
\AppLine{0}{\textbf{if} $\Omega$ has no well-formed candidate \textbf{then return} $K$}
\AppLine{0}{$e\gets\AppCall{CheckEvidence}(\Omega,E)$}
\AppLine{0}{\textbf{if} $e$ is invalid \textbf{then return} $K$}
\AppLine{0}{$\omega\gets\AppCall{ValidateContent}(\Omega,e,K)$}
\AppLine{0}{\textbf{if} $\omega$ is invalid \textbf{then return} $K$}
\AppLine{0}{$o\gets\AppCall{ResolveUpdate}(\Omega,\omega,K)$}
\AppLine{0}{\textbf{if} $o=\textsc{Add}$ \textbf{then}}
\AppLine{1}{$K'\gets\AppCall{Add}(K,\omega)$}
\AppLine{0}{\textbf{else if} $o=\textsc{Revise}$ \textbf{then}}
\AppLine{1}{$K'\gets\AppCall{Revise}(K,\omega)$}
\AppLine{0}{\textbf{else}}
\AppLine{1}{$K'\gets K$}
\AppLine{0}{\textbf{end if}}
\AppLine{0}{Attach $e$ to the admitted identity and record the update provenance}
\AppLine{0}{\textbf{return} $\AppCall{EnforceCapacity}(K')$}
\end{tabular}
\end{AppAlgorithm}

%% file: appendix_style.tex
\definecolor{AppTitleGray}{HTML}{808080}
\definecolor{AppFrameGray}{HTML}{929292}
\definecolor{AppPaperGray}{HTML}{F9F9F9}
\definecolor{AppRule}{HTML}{A6A6A6}
\definecolor{AppMuted}{HTML}{646971}
\newcommand{\AppCode}[1]{{\fontencoding{T1}\ttfamily #1}}
\newcommand{\code}[1]{\AppCode{#1}}
\newcommand{\AppCaption}[2]{%
 \par{\fontsize{9}{10.5}\selectfont\textbf{#1. #2}\par}\vspace{4pt}}
\newcommand{\AppTableCaption}[2]{%
 \refstepcounter{table}\label{#1}\AppCaption{Table~\thetable}{#2}}
\newcommand{\AppNote}[1]{%
 \par\vspace{3pt}{\fontsize{9}{10.5}\selectfont #1\par}}
\setlength{\heavyrulewidth}{.75pt}
\setlength{\lightrulewidth}{.45pt}
\newcommand{\AppRowRule}{\arrayrulecolor{AppRule}\midrule[.35pt]\arrayrulecolor{black}}
\newcommand{\AppGroup}[2]{%
 \multicolumn{#1}{l}{\rule{0pt}{13pt}\textbf{#2}}\\\AppRowRule}
\newenvironment{AppTable}[1][1]{%
 \par\addvspace{6pt}\begingroup\centering
 \begin{minipage}{#1\linewidth}\fontsize{9}{10.5}\selectfont
 \setlength{\parskip}{0pt}\setlength{\tabcolsep}{4.5pt}\renewcommand{\arraystretch}{1.10}%
}{\par\end{minipage}\par\endgroup\addvspace{6pt}}
\newenvironment{AppTablePair}{%
 \par\addvspace{7pt}\begingroup\noindent\begin{minipage}{\linewidth}%
}{\par\end{minipage}\par\endgroup\addvspace{7pt}}
\newenvironment{AppHalfTable}{%
 \begin{minipage}[t]{.48\linewidth}\vspace{0pt}%
 \fontsize{9}{10.5}\selectfont\setlength{\parskip}{0pt}%
 \setlength{\tabcolsep}{3pt}\renewcommand{\arraystretch}{1.10}%
}{\end{minipage}}
\newcommand{\AppField}[2]{#1\newline#2\\[1pt]}
\newcommand{\AppNeedSpace}[1]{%
 \par\begingroup\dimen0=\pagegoal\advance\dimen0 by -\pagetotal
 \ifdim\dimen0<#1\newpage\fi\endgroup}

\NewDocumentEnvironment{AppPanel}{O{} m +b}{%
 \begin{tcolorbox}[enhanced jigsaw,breakable,
   colback=AppPaperGray,colframe=AppFrameGray,
   colbacktitle=AppTitleGray,coltitle=white,
   boxrule=.5pt,arc=2pt,left=10pt,right=10pt,top=6pt,bottom=6pt,
   toptitle=5pt,bottomtitle=5pt,
   fonttitle=\bfseries\fontsize{10}{12}\selectfont,
   fontupper=\fontencoding{T1}\fontsize{9}{10.5}\selectfont,
   before skip=8pt plus 1pt,after skip=8pt plus 1pt,
   title={#2},title after break={#2\space(continued)},pad at break*=3pt,#1]
  \raggedright\setlength{\parskip}{3pt}\setlength{\parindent}{0pt}%
  #3\par
 \end{tcolorbox}%
}{}
\floatstyle{plain}
\restylefloat{algorithm}
\setlength{\textfloatsep}{10pt plus 2pt minus 2pt}
\setlength{\floatsep}{8pt plus 2pt minus 2pt}
\makeatletter
\setlength{\@fptop}{0pt}
\setlength{\@fpsep}{8pt plus 2pt minus 2pt}
\setlength{\@fpbot}{0pt plus 1fil}
\makeatother
\newcounter{AppPrompt}[section]
\renewcommand{\theAppPrompt}{\Alph{section}.\arabic{AppPrompt}}
\NewDocumentEnvironment{AppPromptPanel}{m m +b}{%
 \par\stepcounter{AppPrompt}%
 \begin{AppPanel}[phantom={\addtocounter{AppPrompt}{-1}\refstepcounter{AppPrompt}\label{#1}}]
   {Prompt~\theAppPrompt.\quad #2}#3\end{AppPanel}%
}{}
\newcommand{\AppRegion}[1]{%
 \par\addvspace{5pt}{\bfseries #1\par}\nobreak\vspace{2pt}}
\newcommand{\AppPanelRule}{%
 \par\vspace{3pt}{\color{AppRule}\hrule height .35pt}\vspace{4pt}}
\newcommand{\AppPromptCaption}[3]{%
 \refstepcounter{AppPrompt}\label{#1}%
 \AppNote{\textbf{Prompt~\theAppPrompt. #2} #3}}

\newcounter{AppLine}
\newenvironment{AppAlgorithm}[2]{%
 \begin{algorithm}[!t]\noindent\begin{minipage}{\linewidth}\fontsize{9}{10.5}\selectfont
 \setlength{\parskip}{0pt}\setcounter{AppLine}{0}%
 \refstepcounter{algorithm}\label{#1}%
 \hrule height .65pt\vspace{4pt}
 \textbf{Algorithm~\thealgorithm}\quad #2\par\vspace{4pt}\hrule height .4pt\vspace{6pt}%
}{\par\vspace{5pt}\hrule height .65pt\end{minipage}\end{algorithm}}
\newcommand{\AppInputs}[2]{%
 \textit{Input:} #1\par\vspace{2pt}\textit{Output:} #2\par\vspace{4pt}}
\newcommand{\AppLine}[2]{%
 \stepcounter{AppLine}{\fontsize{8}{10}\selectfont\color{AppMuted}\theAppLine}&%
 \hspace*{#1em}#2\\}
\newcommand{\AppCall}[1]{\operatorname{#1}}
\newcommand{\casecell}[1]{\vspace{3.5pt}#1\par\vspace{3.5pt}}

\makeatletter
\@addtoreset{table}{section}
\@addtoreset{figure}{section}
\@addtoreset{algorithm}{section}
\makeatother
\renewcommand{\thetable}{\Alph{section}.\arabic{table}}
\renewcommand{\thefigure}{\Alph{section}.\arabic{figure}}
\renewcommand{\thealgorithm}{\Alph{section}.\arabic{algorithm}}
\raggedbottom

%% file: appendix_B_experimental_protocol.tex
\section{Experimental Protocol and Implementation}
\label{app:experimental_protocol}

This appendix specifies the evaluation design underlying the main results.

\subsection{Evaluation Scope and Deployment Streams}
\label{app:scenario_composition}

We evaluate I2S in three environments that expose complementary forms of
procedural decision making. ALFWorld~\citep{shridhar2021alfworld} emphasizes
grounded household manipulation with recurring action dependencies.
WebShop~\citep{yao2022webshop} evaluates goal-directed web interaction through
search, inspection, option selection, and purchase decisions.
ScienceWorld~\citep{wang2022scienceworld} requires multi-step scientific
procedures in which intermediate observations determine later actions.
Together, these benchmarks span embodied, web, and scientific interaction,
with different action spaces, feedback signals, and opportunities for
cross-task procedural reuse.

The evaluation contains 334 tasks organized into 15 scenario streams. Each
stream groups tasks that share a broad procedural structure, creating repeated
opportunities for acquired skills to become relevant while preserving
variation in goals, entities, and observations.

\begin{itemize}
    \item \textbf{ALFWorld} uses all 134 official
    \texttt{valid\_unseen} tasks across six families: Examine in Light
    with 18 tasks, Pick and Place with 24, Clean and Place with 31,
    Cool and Place with 21, Heat and Place with 23, and Pick Two and Place
    with 17. These families cover navigation, object acquisition,
    transformation, and placement under different procedural requirements.

    \item \textbf{WebShop} uses 100 test tasks from Beauty, Electronics,
    Fashion, Garden, and Grocery, with 20 tasks per domain. The five domains
    preserve a common interaction interface while varying products,
    attributes, and goal constraints.

    \item \textbf{ScienceWorld} uses 100 test tasks from Plant Growth,
    Melting Point with a known substance, Melting Point with an unknown
    substance, and Conductivity Testing, with 25 tasks per family. These
    families provide diverse scientific procedures with distinct ordering and
    verification requirements.
\end{itemize}

Tasks are evaluated in a fixed order within each scenario. Skill state
persists across tasks in the same stream and is reinitialized at the start of
the next scenario. All compared methods receive the same ordered task
identities within a backend, providing matched deployment streams for quality,
model-use, and token comparisons.

WebShop uses the full catalog, human goals, and upstream retrieval backend. ScienceWorld uses the official text parser with the \texttt{easy}
simplification and compact valid-action presentation. Confidence-adapter
training is described separately in Appendix~\ref{app:reliability}.

\subsection{Models and Collaboration Protocol}
\label{app:frozen_configurations}
\label{app:action_budgets}

Qwen3-8B~\citep{qwen3technicalreport} serves as the small actor throughout the
evaluation. We pair it with Qwen3-32B~\citep{qwen3technicalreport}, DeepSeek-V4-Flash
\citep{deepseekai2026deepseekv4}, and Gemini-2.5-Flash
\citep{comanici2025gemini25}. The Qwen pairing evaluates collaboration within
one model family at different scales, while the DeepSeek and Gemini pairings
evaluate collaboration across model families. Proposal confidence is assessed by the
frozen calibrated Qwen3-8B described in Appendix~\ref{app:reliability}.

For the local Qwen configuration, the small and large actors use 32,768-token
input limits and 8,192-token output limits. Confidence scoring uses a
16,000-token input limit. Post-task skill induction uses a 24,576-token input
limit and reserves up to 16,384 output tokens. Actor and induction requests
enable model thinking and use temperature 0.6, top-$p$ 0.95, top-$k$ 20, and
presence penalty 1.5. Deployment uses the fixed confidence threshold
$\gamma=0.99$.

\paragraph{Interaction budgets.}
The action budgets reflect the typical interaction length of each benchmark.
ALFWorld permits at most 50 environment actions, 16 large-model actions per
task, and four large-model actions per intervention. WebShop uses limits of
15, eight, and three. ScienceWorld uses limits of 100, 30, and four.
Large-model and small-model actions share the same environment horizon.

Visible interaction history is bounded at 24,000 estimated tokens for
ALFWorld, 12,000 for WebShop, and 20,000 for ScienceWorld. The active skill
state contains at most six cards and 2,800 estimated tokens, with up to
900 estimated tokens and eight semantic operations per card. Post-task skill
induction receives the complete lossless induction input within its configured
request budget.

\subsection{Baselines and Matched Comparisons}
\label{app:baseline_adaptations}

The comparison set is designed to separate model capacity, selective routing,
and persistent cross-task knowledge. 

\begin{itemize}
    \item \textbf{Small-Only} is the standalone small-model endpoint and uses
    Qwen3-8B as the sole actor throughout each task.

    \item \textbf{Large-Only} is the standalone large-model endpoint and uses
    the assigned large-model backend throughout each task.

    \item \textbf{AutoMix}~\citep{aggarwal2024automix} provides the routing
    comparison. It uses its own entailment and self-verification mechanism
    with threshold 0.50 to choose between the small and large actors.

    \item \textbf{ExpeL}~\citep{zhao2024expel} represents persistent
    experience-based memory. Our adaptation maintains an insight bank from the
    latest eight task outcomes and updates it every four tasks through the
    method's add, agreement, edit, and removal operations.

    \item \textbf{Cheatsheet}~\citep{suzgun-etal-2026-dynamic} represents
    editable cross-task guidance. It updates the persistent guidance after
    every task through up to three schema-valid add, revise, or remove edits.

    \item \textbf{SkillGen}~\citep{ma2026skillgen} provides the closest
    persistent-skill comparison. Every fourth task, it induces a candidate
    from recent successful and failed trajectories. Candidate quality is
    evaluated through paired replay under candidate-present and
    candidate-absent conditions, and a positive success gain admits the skill.
    One refinement round is available for a second candidate.
\end{itemize}

Persistent-state baselines retain their original acquisition and update logic
within the shared deployment protocol. SkillGen replay is included in its
complete-stream weighted token usage, while primary task quality is computed
from the deployment stream itself.

\paragraph{Matched mechanism controls.}
The full-ALFWorld mechanism study evaluates three matched configurations on
the same 134 tasks, task order, and seeds. Full I2S uses confidence calibration
and reusable skills. \emph{w/o confidence calibration} uses the corresponding
uncalibrated proposal scorer with the same intervention and skill-update
pipeline. \emph{w/o skills \& calibration} combines the uncalibrated scorer
with an empty skill state throughout deployment. These controls separate the
contribution of confidence calibration from the contribution of reusable
skills.

\subsection{Metrics and Complete-Stream Accounting}
\label{app:measurement}

The evaluation measures three complementary aspects of collaboration. Task
quality captures endpoint performance, large-model involvement characterizes
the division of labor during interaction, and weighted token usage measures
the model computation consumed across the complete deployment stream.

\paragraph{Task quality.}
Score follows the native benchmark metric. ALFWorld uses task completion
percentage, WebShop reward is multiplied by 100, and ScienceWorld reports its
native 0--100 score. Benchmark results average task-level scores over the
reported stream.

\paragraph{Large-model involvement.}
L-Step measures the fraction of executed environment actions produced by the
large model. For task $t$, let $H_t$ denote all executed environment actions
and $\ell_t$ the subset produced by the large model. We compute
\[
\mathrm{L\mbox{-}Step}
=
100
\frac{\sum_t \ell_t}{\sum_t H_t}.
\]
LM Use complements L-Step in the matched mechanism study by measuring the
fraction of small-model proposal opportunities that trigger large-model
intervention. A single intervention can execute multiple large-model actions,
so the two metrics capture intervention frequency and executed large-model
share at different levels.

\paragraph{Weighted token usage.}
Let $L$ and $S$ denote charged large-model and small-model output tokens.
Complete-stream weighted token usage is
\[
W=L+0.25S.
\]
The coefficient 0.25 follows the 8B-to-32B model-size ratio of the local Qwen
pair and is fixed across all backends as a common normalization.

For task $t$,
\begin{equation}
L_t
=
\sum_{r\in\mathcal R_t^l}
L_r^{\mathrm{out}},
\qquad
S_t
=
\sum_{r\in\mathcal R_t^s}
S_r^{\mathrm{out}},
\label{eq:token_accounting}
\end{equation}
and $W_t=L_t+0.25S_t$. Reported per-task usage averages $W_t$ across the
stream.

The accounting follows backend-reported output tokens and includes
small-model action generation, confidence assessment, large-model
intervention and recovery, post-task skill induction, baseline state updates,
and auxiliary verification when applicable. Provider-accounted reasoning
output is counted once as part of the reported output usage.

\paragraph{Streamwise aggregation.}
Skill state evolves independently within the six ALFWorld, five WebShop, and
four ScienceWorld scenarios. For Figure~\ref{fig:collaboration_evolution},
each scenario is divided into five chronological windows according to
normalized within-scenario progress. Benchmark curves average the three
large-model backends, and the overall curve gives equal weight to the nine
benchmark--backend settings. Cumulative $W$ sums all charged model usage
attributed to the completed prefix.

\subsection{Diagnostic Protocols}
\label{app:motivation_protocol}
\label{app:skill_diagnostics}
\label{app:robustness}

\paragraph{Repeated-goal analysis.}
Figure~\ref{fig:motivation} uses AutoMix with Qwen3-8B and Qwen3-32B on
ALFWorld. Within each task-family stream, a task is counted as repeated when
its canonical goal has appeared earlier in the same family. Early, Middle, and
Late denote consecutive thirds of each family stream. Large-model reliance is
the fraction of executed decision steps produced by the large model within the
same stage.

\paragraph{Cross-task skill reuse.}
Appendix~\ref{app:results_rq3} further traces how cited skills enter later
execution. Unassisted execution counts skill-citing decisions carried out by
the small model autonomously. Verified local effects count those executions
followed by a native environment acknowledgement aligned with the cited skill
operation and expected outcome. Representative acquisition, revision, and
reuse trajectories are reported in Appendix~\ref{app:skill_evolution_cases}.

\paragraph{Confidence diagnostics.}
Figure~\ref{fig:confidence_ablation} uses the matched ALFWorld configuration
with Qwen3-8B and DeepSeek-V4-Flash. Proposal-level diagnostics are computed on
1,490 labeled deployment contexts from the full 134-task stream. ROC--AUC~\citep{fawcett2006roc}
measures discrimination between supported and unsupported proposals, and the
risk--coverage curve~\citep{geifman2017selective} traces accepted-proposal error as the confidence
threshold varies.

Expected calibration error~\citep{guo2017calibration} uses 15 equal-width confidence bins,
\[
\mathrm{ECE}
=
\sum_b
\frac{n_b}{N}
\left|
\bar p_b-\bar z_b
\right|.
\]

%% file: appendix_C_results.tex
\begingroup
\setlength{\intextsep}{6pt plus 1pt minus 1pt}
\setlength{\abovecaptionskip}{6pt}

\AppNeedSpace{150pt} %
\section{Additional Experimental Results}
\label{app:experimental_results}
\suppressfloats[t] %

\begin{figure}[!htbp]
\centering
\includegraphics[width=\linewidth]
{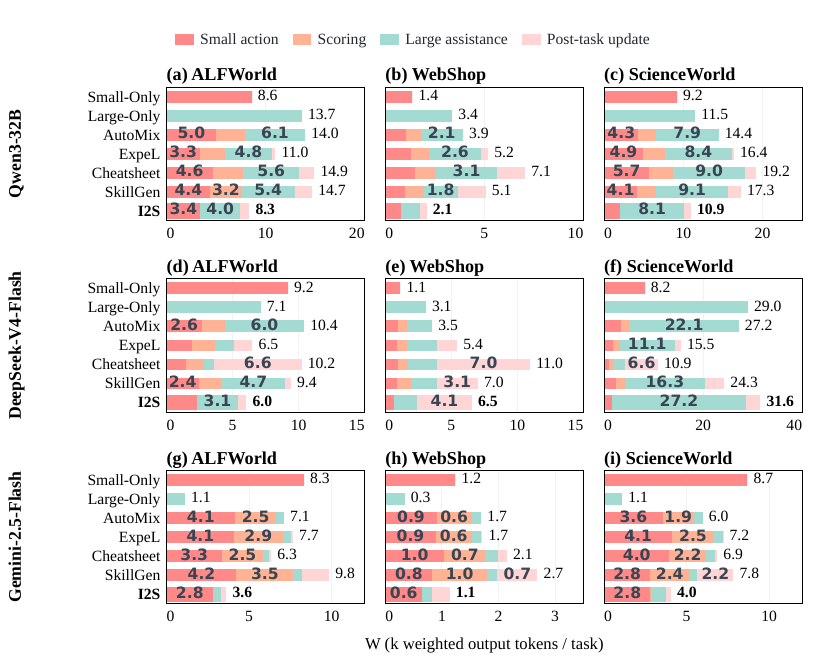}
\caption{\textbf{Complete-stream weighted token composition.}
Bars decompose $W$ into small-model action generation, confidence assessment,
large-model assistance, and post-task updates for every method, benchmark, and
backend. Bar-end labels report $W$ in thousands of weighted output tokens per
task.}
\label{i2sasset:rq1_cost_composition}
\end{figure}

This appendix provides the detailed evidence underlying the main experimental
findings. We first decompose complete-stream model usage, then examine
cross-task skill reuse at the scenario level, illustrate representative skill
lifecycles, and finally report the matched mechanism ablations and confidence
diagnostics.

\subsection{Complete-Stream Efficiency}
\label{app:results_rq1}

Figure~\ref{i2sasset:rq1_cost_composition} decomposes weighted token usage into
the model calls that occur during deployment. Post-task skill induction is charged alongside online action
generation and intervention.

Across the nine benchmark--backend settings, I2S uses fewer weighted tokens
than AutoMix in seven settings and fewer than SkillGen in eight, while
improving task quality in all nine comparisons.

\begin{table}[!htbp]
\centering
\caption{\textbf{Execution and large-model interaction statistics.}
All entries are mean counts per task. Steps denotes executed environment
actions, Large steps the subset executed by the large model, and Large calls
all large-model requests used for assistance or post-task updates.}
\begingroup
\fontsize{8.2}{9.2}\selectfont
\setlength{\tabcolsep}{1.5pt}
\renewcommand{\arraystretch}{1.00}
\edef\IISMethodHeaderRaise{\the\dimexpr(\baselineskip+\aboverulesep+\belowrulesep+\cmidrulewidth)/2\relax}
\begin{tabular*}{\linewidth}{@{\extracolsep{\fill}}l*{9}{r}@{}}
\toprule
& \multicolumn{3}{c}{ALFWorld} & \multicolumn{3}{c}{WebShop} & \multicolumn{3}{c}{ScienceWorld} \\
\cmidrule(lr){2-4}\cmidrule(lr){5-7}\cmidrule(lr){8-10}
\raisebox{\IISMethodHeaderRaise}[0pt][0pt]{Method} & Steps & Large steps & Large calls & Steps & Large steps & Large calls & Steps & Large steps & Large calls \\
\midrule
\multicolumn{10}{c}{\cellcolor{groupgray}\textit{Qwen3-8B + Qwen3-32B}} \\
Small-Only & 27.74 & 0.00 & 0.00 & 5.80 & 0.00 & 0.00 & 31.10 & 0.00 & 0.00 \\
Large-Only & 21.82 & 21.82 & 21.82 & 6.50 & 6.50 & 6.50 & 16.03 & 16.03 & 16.03 \\
AutoMix & 24.99 & 7.98 & 7.98 & 7.31 & 3.48 & 3.48 & 23.66 & 10.32 & 10.32 \\
ExpeL & 20.69 & 6.37 & 6.60 & 8.18 & 3.83 & 4.08 & 25.44 & 11.10 & 11.34 \\
Cheatsheet & 21.69 & 6.57 & 7.57 & 8.96 & 4.28 & 5.28 & 28.29 & 12.38 & 13.38 \\
SkillGen & 22.89 & 7.19 & 8.78 & 6.52 & 2.85 & 4.31 & 23.46 & 11.45 & 12.47 \\
\textbf{I2S} & 18.22 & 5.89 & 6.68 & 4.90 & 1.47 & 1.74 & 16.74 & 11.50 & 12.11 \\
\midrule
\multicolumn{10}{c}{\cellcolor{groupgray}\textit{Qwen3-8B + DeepSeek-V4-Flash}} \\
Small-Only & 28.99 & 0.00 & 0.00 & 5.10 & 0.00 & 0.00 & 27.87 & 0.00 & 0.00 \\
Large-Only & 12.56 & 12.56 & 12.60 & 5.80 & 5.80 & 5.82 & 11.89 & 11.89 & 12.27 \\
AutoMix & 17.07 & 5.79 & 5.81 & 6.53 & 2.96 & 2.97 & 18.21 & 7.89 & 8.09 \\
ExpeL & 13.91 & 3.12 & 3.35 & 6.29 & 3.05 & 3.32 & 11.95 & 4.76 & 5.12 \\
Cheatsheet & 11.45 & 1.91 & 2.91 & 6.23 & 2.84 & 3.87 & 8.69 & 2.36 & 3.36 \\
SkillGen & 16.12 & 5.25 & 5.61 & 6.22 & 2.69 & 4.86 & 13.80 & 5.83 & 8.01 \\
\textbf{I2S} & 14.77 & 4.59 & 5.37 & 4.82 & 2.08 & 2.70 & 12.55 & 9.08 & 9.89 \\
\midrule
\multicolumn{10}{c}{\cellcolor{groupgray}\textit{Qwen3-8B + Gemini-2.5-Flash}} \\
Small-Only & 27.35 & 0.00 & 0.00 & 5.45 & 0.00 & 0.00 & 30.57 & 0.00 & 0.00 \\
Large-Only & 20.64 & 20.64 & 20.64 & 5.87 & 5.87 & 5.87 & 20.66 & 20.66 & 20.66 \\
AutoMix & 21.60 & 7.05 & 7.05 & 6.25 & 2.74 & 2.79 & 20.93 & 9.19 & 9.22 \\
ExpeL & 23.26 & 8.35 & 8.59 & 6.00 & 2.54 & 2.85 & 22.69 & 9.78 & 10.04 \\
Cheatsheet & 20.00 & 6.82 & 7.82 & 7.00 & 3.48 & 4.56 & 20.28 & 8.31 & 9.35 \\
SkillGen & 21.86 & 7.46 & 10.07 & 6.40 & 3.04 & 5.27 & 16.16 & 7.48 & 11.96 \\
\textbf{I2S} & 16.81 & 6.54 & 7.41 & 4.64 & 2.10 & 2.70 & 19.36 & 12.67 & 13.51 \\
\bottomrule
\end{tabular*}
\endgroup
\label{i2sasset:rq1_secondary_resources}
\end{table}

Table~\ref{i2sasset:rq1_secondary_resources} complements token accounting with
interaction-level statistics. Steps capture trajectory length, while Large
steps and Large calls separate executed large-model actions from the requests
used by the collaboration mechanism. The resulting profiles show that similar
weighted-token totals can arise from different combinations of trajectory
length, intervention frequency, and post-task computation.

\subsection{Cross-Task Skill Reuse}
\label{app:results_rq3}

The aggregate reuse analysis in Section~\ref{sec:persistent_state} is further
resolved by task family and large-model backend in Figure
\ref{i2sasset:rq3_family_backend_reuse_heatmap}. Skills are formed and reused across all three environments, showing that cross-task reuse extends
across different interaction structures.

\begin{figure}[!htbp]
\centering
\setlength{\abovecaptionskip}{3pt}
\includegraphics[width=.86\linewidth,trim=0 22bp 0 0,clip]
{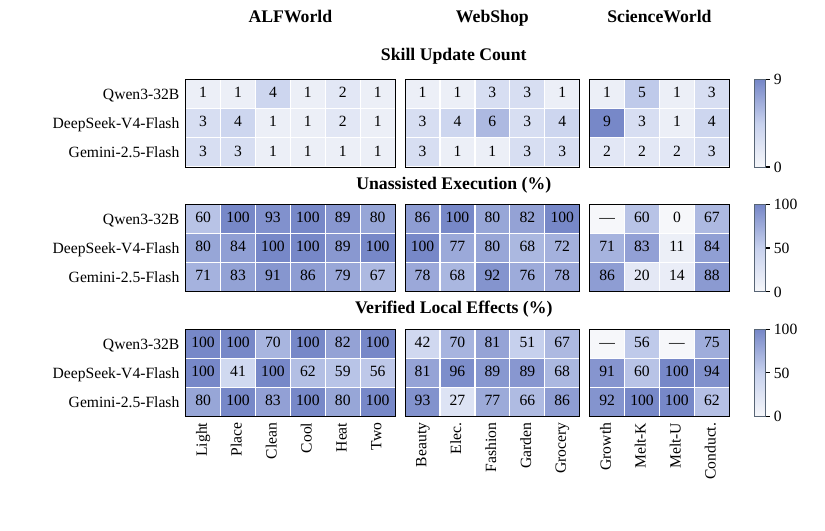}
\caption{\textbf{Skill formation and later execution.}
Columns group task families by benchmark and each family repeats the three
large-model backends. Skill Update Count reports \textsc{Add} and
\textsc{Revise} outcomes. Unassisted Execution is the percentage of later
skill-citing decisions executed by the small model without takeover, and
Verified Local Effects is the percentage of those executions followed by a
native acknowledgement aligned with the cited skill operation and outcome.
Melt-K and Melt-U denote the known- and unknown-substance melting-point
families.}
\label{i2sasset:rq3_family_backend_reuse_heatmap}
\label{fig:rq3_reuse_atlas}
\end{figure}

\paragraph{Observed later execution.}
Across the main evaluation streams, 675 of 856 later skill-citing decisions
(78.9\%) are executed by the small model without large-model takeover. Among
these autonomous executions, 519 (76.9\%) receive a native environment
acknowledgement aligned with the cited skill operation and expected outcome.
A further 136 executions (20.1\%) increase the native task score at the same
step. Together, these measurements trace acquired skills from later retrieval
to autonomous execution and observable environment response.

\FloatBarrier
\subsection{Skill Evolution Cases}
\label{app:skill_evolution_cases}
\label{app:qualitative_case}

The following cases illustrate the lifecycle summarized by
Figure~\ref{i2sasset:skill_lifecycle}. Each example follows a skill from
intervention evidence to an \textsc{Add}, \textsc{Retain}, or
\textsc{Revise} update and then to later small-model use. The examples are
drawn from ALFWorld, WebShop, and ScienceWorld deployments with Qwen3-8B and
DeepSeek-V4-Flash. Task text, actions, environment feedback, and stored skill
fields are reproduced from the deployment logs, with marked excerpts for long
WebShop observations.

\begingroup%
\definecolor{IISCaseBorder}{HTML}{DADDE0}
\definecolor{IISCaseTitle}{HTML}{E3E4E5}
\definecolor{IISCaseTask}{HTML}{EDF6EC}
\definecolor{IISCaseContext}{HTML}{F5F5F7}
\definecolor{IISCaseAction}{HTML}{FCF0F4}
\definecolor{IISCaseOutcome}{HTML}{EDF4FC}
\newcounter{iiscase}
\renewcommand{\theiiscase}{C.\arabic{iiscase}}
\providecommand{\theHiiscase}{\theiiscase}
\newcommand{\IISLiteral}[1]{{\ttfamily\color{black}#1}}
\newcommand{\IISCase}[3]{\par\begingroup
  \color{black}\fontencoding{T1}\fontsize{9.5}{11.7}\selectfont
  \setlength{\tabcolsep}{6pt}\renewcommand{\arraystretch}{1.04}%
  \setlength{\LTpre}{8pt}\setlength{\LTpost}{8pt}%
  \edef\IISCaseRightWidth{\the\dimexpr\linewidth-65pt-4\tabcolsep\relax}%
  \edef\IISCaseTitleWidth{\the\dimexpr\linewidth-2\tabcolsep\relax}%
  \def\LTcaptype{iiscase}%
  \begin{longtable}{>{\bfseries\raggedright\arraybackslash}p{65pt}>{\raggedright\arraybackslash}p{\IISCaseRightWidth}}
  \rowcolor{IISCaseTitle}\multicolumn{2}{p{\IISCaseTitleWidth}}{\label{#1}\fontsize{10.2}{12.3}\selectfont\bfseries
    Example \theiiscase.\enspace #2}\\[3pt]
  \endfirsthead
  \rowcolor{IISCaseTitle}\multicolumn{2}{p{\IISCaseTitleWidth}}{\fontsize{10.2}{12.3}\selectfont\bfseries
    Example \theiiscase.\enspace #2 (continued)}\\[3pt]
  \endhead
  \arrayrulecolor{IISCaseBorder}\hline
  \endfoot
  \arrayrulecolor{IISCaseBorder}\hline
  \endlastfoot
  #3
  \end{longtable}\arrayrulecolor{black}\endgroup}
\IISCase{ex:skill_acquisition}{ALFWorld --- acquisition skill and later autonomous reuse}{
\rowcolor{IISCaseTask}Source task & put some peppershaker on drawer. \\[2pt]
\rowcolor{IISCaseAction}Intervention & \textbf{Small proposal (withheld):} \IISLiteral{inventory}\par \textbf{Large action:} \IISLiteral{go to countertop 3}\par \textbf{Feedback:} You arrive at countertop 3. On the countertop 3, you see a apple 1, a bread 1, a butterknife 2, a butterknife 1, a cup 2, a egg 2, a houseplant 1, a knife 3, a knife 2, a pan 2, a peppershaker 1, and a vase 3.\par \textbf{Large action:} \IISLiteral{take peppershaker 1 from countertop 3}\par \textbf{Feedback:} You pick up the peppershaker 1 from the countertop 3. \\[2pt]
\rowcolor{IISCaseContext}State update & \textbf{ADD.} The admitted acquisition skill is reproduced below. \\[2pt]
\rowcolor{IISCaseContext}Applicability & \IISLiteral{[\textquotedbl{}transfer\_task(target,destination)\textquotedbl{},}\par \IISLiteral{\textquotedbl{}not\_holding(target)\textquotedbl{},}\par \IISLiteral{\textquotedbl{}visible(target,candidate)\textquotedbl{}]} \\[2pt]
\rowcolor{IISCaseContext}Procedure & \IISLiteral{[\{\textquotedbl{}op\textquotedbl{}: \textquotedbl{}ACQUIRE\textquotedbl{}, \textquotedbl{}args\textquotedbl{}: [\textquotedbl{}target\textquotedbl{},}\par \IISLiteral{\textquotedbl{}candidate\textquotedbl{}]\}]} \\[2pt]
\rowcolor{IISCaseContext}Outcome check & \IISLiteral{[\textquotedbl{}holding(target)\textquotedbl{}]} \\[2pt]
\rowcolor{IISCaseContext}Fallback & \IISLiteral{\{\textquotedbl{}when\textquotedbl{}: [\textquotedbl{}visible(target,candidate)\textquotedbl{},}\par \IISLiteral{\textquotedbl{}not\_holding(target)\textquotedbl{}], \textquotedbl{}procedure\textquotedbl{}: [\{\textquotedbl{}op\textquotedbl{}:}\par \IISLiteral{\textquotedbl{}INSPECT\textquotedbl{}, \textquotedbl{}args\textquotedbl{}: [\textquotedbl{}candidate\textquotedbl{}]\}, \{\textquotedbl{}op\textquotedbl{}:}\par \IISLiteral{\textquotedbl{}ACQUIRE\textquotedbl{}, \textquotedbl{}args\textquotedbl{}: [\textquotedbl{}target\textquotedbl{}, \textquotedbl{}candidate\textquotedbl{}]\}],}\par \IISLiteral{\textquotedbl{}outcome\_check\textquotedbl{}: [\textquotedbl{}holding(target)\textquotedbl{}]\}} \\[2pt]
\rowcolor{IISCaseOutcome}Later reuse & \textbf{Task:} put a pencil in shelf.\par \textbf{Small action (skill cited; no takeover):} \IISLiteral{take pencil 1 from desk 1}\par \textbf{Feedback:} You pick up the pencil 1 from the desk 1.\par \textbf{Native score at this step:} 0$\rightarrow$0. \par \textbf{Task success:} yes; native task score 1/1. Large-model actions over the whole task: 0/8. \\[2pt]
}

\IISCase{ex:skill_revision}{ALFWorld --- revision and repeated reuse}{
\rowcolor{IISCaseTask}Revision task & put a saltshaker in drawer. \\[2pt]
\rowcolor{IISCaseContext}Observed state & You open the cabinet 2. The cabinet 2 is open. In it, you see a plate 1, a saltshaker 1, and a soapbottle 1. \\[2pt]
\rowcolor{IISCaseAction}Intervention & \textbf{Small proposal (withheld):} \IISLiteral{go to cabinet 2}\par \textbf{Large action:} \IISLiteral{take saltshaker 1 from cabinet 2}\par \textbf{Feedback:} You pick up the saltshaker 1 from the cabinet 2.\par \textbf{Large action:} \IISLiteral{go to drawer 3}\par \textbf{Feedback:} You arrive at drawer 3. The drawer 3 is open. In it, you see nothing. \\[2pt]
\rowcolor{IISCaseContext}Before & \IISLiteral{[\{\textquotedbl{}op\textquotedbl{}: \textquotedbl{}ACQUIRE\textquotedbl{}, \textquotedbl{}args\textquotedbl{}: [\textquotedbl{}target\textquotedbl{},}\par \IISLiteral{\textquotedbl{}candidate\textquotedbl{}]\}]} \\[2pt]
\rowcolor{IISCaseContext}After & \textbf{REVISE.} \IISLiteral{[\{\textquotedbl{}op\textquotedbl{}: \textquotedbl{}ACQUIRE\textquotedbl{}, \textquotedbl{}args\textquotedbl{}: [\textquotedbl{}target\textquotedbl{},}\par \IISLiteral{\textquotedbl{}candidate\textquotedbl{}]\}, \{\textquotedbl{}op\textquotedbl{}: \textquotedbl{}VERIFY\textquotedbl{}, \textquotedbl{}args\textquotedbl{}:}\par \IISLiteral{[\textquotedbl{}holding(target)\textquotedbl{}]\}]} \\[2pt]
\rowcolor{IISCaseContext}Other fields & Applicability, outcome check, and fallback remain exactly as in Example~\ref{ex:skill_acquisition}. \\[2pt]
\rowcolor{IISCaseOutcome}Later reuse A & \textbf{Task:} put a peppershaker in drawer.\par \textbf{Small action (skill cited; no takeover):} \IISLiteral{take peppershaker 1 from countertop 1}\par \textbf{Feedback:} You pick up the peppershaker 1 from the countertop 1.\par \textbf{Native score at this step:} 0$\rightarrow$0. \par \textbf{Task success:} yes; native task score 1/1. Large-model actions over the whole task: 0/12. \\[2pt]
\rowcolor{IISCaseOutcome}Later reuse B & \textbf{Task:} put some soapbottle on toilet.\par \textbf{Small action (skill cited; no takeover):} \IISLiteral{take soapbottle 2 from cabinet 3}\par \textbf{Feedback:} You pick up the soapbottle 2 from the cabinet 3.\par \textbf{Native score at this step:} 0$\rightarrow$0. \par \textbf{Task success:} yes; native task score 1/1. Large-model actions over the whole task: 4/9. \\[2pt]
}

\IISCase{ex:skill_placement}{ALFWorld --- placement skill with task-score progress}{
\rowcolor{IISCaseTask}Source task & put a saltshaker in drawer. \\[2pt]
\rowcolor{IISCaseAction}Intervention & \textbf{Small proposal (withheld):} \IISLiteral{move saltshaker 1 to drawer 1}\par \textbf{Large action:} \IISLiteral{go to drawer 1}\par \textbf{Feedback:} You arrive at drawer 1. The drawer 1 is open. In it, you see a creditcard 1.\par \textbf{Large action:} \IISLiteral{move saltshaker 1 to drawer 1}\par \textbf{Feedback:} You move the saltshaker 1 to the drawer 1. \\[2pt]
\rowcolor{IISCaseContext}State update & \textbf{ADD.} The admitted placement skill is reproduced below: \\[2pt]
\rowcolor{IISCaseContext}Applicability & \IISLiteral{[\textquotedbl{}transfer\_task(target,destination)\textquotedbl{},}\par \IISLiteral{\textquotedbl{}holding(target)\textquotedbl{}, \textquotedbl{}at(destination)\textquotedbl{}]} \\[2pt]
\rowcolor{IISCaseContext}Procedure & \IISLiteral{[\{\textquotedbl{}op\textquotedbl{}: \textquotedbl{}PLACE\textquotedbl{}, \textquotedbl{}args\textquotedbl{}: [\textquotedbl{}target\textquotedbl{},}\par \IISLiteral{\textquotedbl{}destination\textquotedbl{}]\}, \{\textquotedbl{}op\textquotedbl{}: \textquotedbl{}VERIFY\textquotedbl{}, \textquotedbl{}args\textquotedbl{}:}\par \IISLiteral{[\textquotedbl{}placed(target,destination)\textquotedbl{}]\}]} \\[2pt]
\rowcolor{IISCaseContext}Outcome check & \IISLiteral{[\textquotedbl{}placed(target,destination)\textquotedbl{}]} \\[2pt]
\rowcolor{IISCaseContext}Fallback & \IISLiteral{\{\textquotedbl{}when\textquotedbl{}: [\textquotedbl{}holding(target)\textquotedbl{},}\par \IISLiteral{\textquotedbl{}placement\_unconfirmed(target,destination)\textquotedbl{}],}\par \IISLiteral{\textquotedbl{}procedure\textquotedbl{}: [\{\textquotedbl{}op\textquotedbl{}: \textquotedbl{}NAVIGATE\textquotedbl{}, \textquotedbl{}args\textquotedbl{}:}\par \IISLiteral{[\textquotedbl{}destination\textquotedbl{}]\}, \{\textquotedbl{}op\textquotedbl{}: \textquotedbl{}PLACE\textquotedbl{}, \textquotedbl{}args\textquotedbl{}:}\par \IISLiteral{[\textquotedbl{}target\textquotedbl{}, \textquotedbl{}destination\textquotedbl{}]\}, \{\textquotedbl{}op\textquotedbl{}: \textquotedbl{}VERIFY\textquotedbl{},}\par \IISLiteral{\textquotedbl{}args\textquotedbl{}: [\textquotedbl{}placed(target,destination)\textquotedbl{}]\}],}\par \IISLiteral{\textquotedbl{}outcome\_check\textquotedbl{}: [\textquotedbl{}placed(target,destination)\textquotedbl{}]\}} \\[2pt]
\rowcolor{IISCaseOutcome}Later reuse & \textbf{Task:} put some soapbottle on toilet.\par \textbf{Small action (skill cited; no takeover):} \IISLiteral{move soapbottle 2 to toilet 1}\par \textbf{Feedback:} You move the soapbottle 2 to the toilet 1.\par \textbf{Native score at this step:} 0$\rightarrow$1. \par \textbf{Task success:} yes; native task score 1/1. Large-model actions over the whole task: 4/9. \\[2pt]
\rowcolor{IISCaseOutcome}Task context & This is the same later task as Example~\ref{ex:skill_revision}, reuse B. The small model first cites the revised acquisition skill, navigates to the toilet, then cites this placement skill. The final placement increases the native task score; earlier steps include large-model assistance. \\[2pt]
}

\IISCase{ex:skill_option}{WebShop --- option-selection skill and retention}{
\rowcolor{IISCaseTask}Source task & i want a highly pigmented lip gloss that is in the color r901, and price lower than 40.00 dollars \\[2pt]
\rowcolor{IISCaseAction}Intervention & \textbf{Small proposal (withheld):} \IISLiteral{click[r901]}\par \textbf{Large action:} \IISLiteral{click[r901]}\par \textbf{Feedback (excerpt):} You have clicked r901.\par [...]\par \IISLiteral{  [clicked button] r901 [clicked button\_]}\par [...] \\[2pt]
\rowcolor{IISCaseContext}State update & \textbf{ADD.} The large model executes the same option proposed by the small model. \\[2pt]
\rowcolor{IISCaseContext}Applicability & \IISLiteral{[\textquotedbl{}item\_details(item)\textquotedbl{}]} \\[2pt]
\rowcolor{IISCaseContext}Procedure & \IISLiteral{[\{\textquotedbl{}op\textquotedbl{}: \textquotedbl{}SELECT\_OPTION\textquotedbl{}, \textquotedbl{}args\textquotedbl{}: [\textquotedbl{}option\textquotedbl{}]\}]} \\[2pt]
\rowcolor{IISCaseContext}Outcome check & \IISLiteral{[\textquotedbl{}option\_selected(option)\textquotedbl{}]} \\[2pt]
\rowcolor{IISCaseContext}Fallback & \IISLiteral{\{\textquotedbl{}when\textquotedbl{}: [\textquotedbl{}option\_selected\_unconfirmed(option)\textquotedbl{}],}\par \IISLiteral{\textquotedbl{}procedure\textquotedbl{}: [\{\textquotedbl{}op\textquotedbl{}: \textquotedbl{}SELECT\_OPTION\textquotedbl{}, \textquotedbl{}args\textquotedbl{}:}\par \IISLiteral{[\textquotedbl{}option\textquotedbl{}]\}], \textquotedbl{}outcome\_check\textquotedbl{}:}\par \IISLiteral{[\textquotedbl{}option\_selected(option)\textquotedbl{}]\}} \\[2pt]
\rowcolor{IISCaseTask}Later task & i\textquotesingle{}m looking for a lip pencil high pigmented for long lasting and melrose place color, and price lower than 40.00 dollars \\[2pt]
\rowcolor{IISCaseAction}New evidence & \textbf{Small proposal (withheld):} \IISLiteral{click[buy now]}\par \textbf{Large action:} \IISLiteral{click[melrose place]}\par \textbf{Feedback (excerpt):} You have clicked melrose place.\par [...]\par \IISLiteral{  [clicked button] melrose place [clicked button\_]}\par [...] \\[2pt]
\rowcolor{IISCaseOutcome}State update & \textbf{RETAIN.} All four operative fields remain unchanged after this additional supported option-selection example. \\[2pt]
}

\IISCase{ex:skill_option_reuse}{WebShop --- repeated option-selection reuse}{
\rowcolor{IISCaseContext}Available skill & The option-selection skill in Example~\ref{ex:skill_option}, with its operative fields unchanged. Each action below explicitly cites this skill. \\[2pt]
\rowcolor{IISCaseTask}Later reuse A & \textbf{Task:} i need a long lasting 6.76 fl oz bottle of l\textquotesingle{}eau d\textquotesingle{}issey, and price lower than 90.00 dollars\par \textbf{Small action (skill cited; no takeover):} \IISLiteral{click[6.76 fl oz (pack of 1)]}\par \textbf{Feedback (excerpt):} You have clicked 6.76 fl oz (pack of 1).\par [...]\par \IISLiteral{  [clicked button] 6.76 fl oz (pack of 1) [clicked button\_]}\par [...]\par \textbf{Native score at this step:} 0$\rightarrow$0. \par \textbf{Task success:} yes; native task score 1/1. Large-model actions over the whole task: 0/4. \\[2pt]
\rowcolor{IISCaseAction}Later reuse B & \textbf{Task:} i want a body wash that is dermatologist tested. it should have a cucumber and aloe scent, and price lower than 30.00 dollars\par \textbf{Small action (skill cited; no takeover):} \IISLiteral{click[cucumber + aloe]}\par \textbf{Feedback (excerpt):} You have clicked cucumber + aloe.\par [...]\par \IISLiteral{  [clicked button] cucumber + aloe [clicked button\_]}\par [...]\par \textbf{Native score at this step:} 0$\rightarrow$0. \par \textbf{Task success:} yes; native task score 1/1. Large-model actions over the whole task: 2/8. \\[2pt]
\rowcolor{IISCaseOutcome}Later reuse C & \textbf{Task:} i would like a 34 piece set of some long lasting press on nails, and price lower than 30.00 dollars\par \textbf{Small action (skill cited; no takeover):} \IISLiteral{click[34 piece set]}\par \textbf{Feedback (excerpt):} You have clicked 34 piece set.\par [...]\par \IISLiteral{  [clicked button] 34 piece set [clicked button\_]}\par [...]\par \textbf{Native score at this step:} 0$\rightarrow$0. \par \textbf{Task success:} no; native task score 0.75/1. Large-model actions over the whole task: 0/4. \\[2pt]
\rowcolor{IISCaseOutcome}Observed scope & The environment acknowledges the selected option in all three later tasks. Two tasks reach full reward, while the third reaches 0.75 with no large-model actions. \\[2pt]
}

\IISCase{ex:skill_device}{ScienceWorld --- device activation across later tasks}{
\rowcolor{IISCaseTask}Source task & Your task is to grow a peach plant from seed. Seeds can be found in the bathroom. First, focus on a seed. Then, make changes to the environment that grow the plant until it reaches the reproduction life stage. \\[2pt]
\rowcolor{IISCaseAction}Intervention & \textbf{Small proposal (withheld):} \IISLiteral{wait}\par \textbf{Large action:} \IISLiteral{activate sink}\par \textbf{Feedback:} The sink is now activated. \\[2pt]
\rowcolor{IISCaseContext}State update & \textbf{ADD.} The admitted device-activation skill is reproduced below: \\[2pt]
\rowcolor{IISCaseContext}Applicability & \IISLiteral{[\textquotedbl{}device\_active\_unconfirmed(device)\textquotedbl{}]} \\[2pt]
\rowcolor{IISCaseContext}Procedure & \IISLiteral{[\{\textquotedbl{}op\textquotedbl{}: \textquotedbl{}ACTIVATE\_DEVICE\textquotedbl{}, \textquotedbl{}args\textquotedbl{}: [\textquotedbl{}device\textquotedbl{}]\}]} \\[2pt]
\rowcolor{IISCaseContext}Outcome check & \IISLiteral{[\textquotedbl{}device\_active(device)\textquotedbl{}]} \\[2pt]
\rowcolor{IISCaseContext}Fallback & \IISLiteral{\{\textquotedbl{}when\textquotedbl{}: [\textquotedbl{}device\_active\_unconfirmed(device)\textquotedbl{}],}\par \IISLiteral{\textquotedbl{}procedure\textquotedbl{}: [\{\textquotedbl{}op\textquotedbl{}: \textquotedbl{}ACTIVATE\_DEVICE\textquotedbl{}, \textquotedbl{}args\textquotedbl{}:}\par \IISLiteral{[\textquotedbl{}device\textquotedbl{}]\}], \textquotedbl{}outcome\_check\textquotedbl{}:}\par \IISLiteral{[\textquotedbl{}device\_active(device)\textquotedbl{}]\}} \\[2pt]
\rowcolor{IISCaseTask}Later reuse A & \textbf{Task:} Your task is to grow a peach plant from seed. Seeds can be found in the workshop. First, focus on a seed. Then, make changes to the environment that grow the plant until it reaches the reproduction life stage.\par \textbf{Small action (skill cited; no takeover):} \IISLiteral{activate sink}\par \textbf{Feedback:} The sink is now activated.\par \textbf{Native score at this step:} 33$\rightarrow$33. \par \textbf{Task success:} no; native task score 34/100. Large-model actions over the whole task: 23/28. \\[2pt]
\rowcolor{IISCaseOutcome}Later reuse B & \textbf{Task:} Your task is to grow a peach plant from seed. Seeds can be found in the living room. First, focus on a seed. Then, make changes to the environment that grow the plant until it reaches the reproduction life stage.\par \textbf{Small action (skill cited; no takeover):} \IISLiteral{activate sink}\par \textbf{Feedback:} The sink is now activated.\par \textbf{Native score at this step:} 36$\rightarrow$36. \par \textbf{Task success:} yes; native task score 100/100. Large-model actions over the whole task: 11/15. \\[2pt]
}
\endgroup

\subsection{Ablation and Confidence Calibration}
\label{app:results_rq4}
\label{app:results_supporting_evidence}
\suppressfloats[t] %

Table~\ref{i2sasset:mechanism_exact} expands the matched full-ALFWorld
comparison used in Section~\ref{sec:mechanism_analysis}. The controls separate
the effect of confidence calibration from the combined system that
also carries skills across tasks.

\begin{table}[!htb]
\centering
\caption{\textbf{Matched ALFWorld mechanism ablations.}
All configurations use Qwen3-8B and DeepSeek-V4-Flash on the same 134 tasks,
task order, and seeds. $\Delta$ reports the change from each ablation to Full
I2S in the favorable direction. Weighted output tokens use $W=L+0.25S$, and
k denotes 1,000 tokens.}
\begingroup
\fontsize{8.5}{10.1}\selectfont
\setlength{\tabcolsep}{3pt}\renewcommand{\arraystretch}{1.12}
\setlength{\aboverulesep}{2pt}\setlength{\belowrulesep}{2pt}
\edef\IISHeaderShift{\the\dimexpr(\arraystretch\baselineskip+\aboverulesep+\belowrulesep+\cmidrulewidth)/2\relax}
\definecolor{IISDeltaGreen}{HTML}{2B7A50}
\definecolor{IISDeltaRed}{HTML}{B84A48}
\begin{tabular*}{\linewidth}{@{\extracolsep{\fill}}l*{5}{c}@{}}
\toprule
\raisebox{-\IISHeaderShift}[0pt][0pt]{\textbf{Metric}} & \multicolumn{1}{c}{\raisebox{-\IISHeaderShift}[0pt][0pt]{\textbf{Full I2S}}} & \multicolumn{2}{c}{\textbf{w/o confidence calibration}} & \multicolumn{2}{c}{\textbf{w/o skills \& calibration}} \\
\cmidrule(lr){3-4}\cmidrule(lr){5-6}
& \multicolumn{1}{c}{} & Value & $\Delta$ & Value & $\Delta$ \\
\midrule
\rowcolor{groupgray}\multicolumn{6}{l}{\textit{Task quality}\strut} \\
Score $\uparrow$ & \textbf{100.00} & 94.78 & \textcolor{IISDeltaGreen}{\ensuremath{\mathbf{+5.22}}} & 95.52 & \textcolor{IISDeltaGreen}{\ensuremath{\mathbf{+4.48}}} \\
\addlinespace[3pt]
\rowcolor{groupgray}\multicolumn{6}{l}{\textit{Intervention}\strut} \\
LM Use (\%) $\downarrow$ & \textbf{12.35} & 36.36 & \textcolor{IISDeltaGreen}{\ensuremath{\mathbf{+24.01}}} & 30.89 & \textcolor{IISDeltaGreen}{\ensuremath{\mathbf{+18.53}}} \\
Interventions/task $\downarrow$ & \textbf{1.43} & 2.84 & \textcolor{IISDeltaGreen}{\ensuremath{\mathbf{+1.41}}} & 2.51 & \textcolor{IISDeltaGreen}{\ensuremath{\mathbf{+1.09}}} \\
\addlinespace[3pt]
\rowcolor{groupgray}\multicolumn{6}{l}{\textit{Output tokens (k/task)}\strut} \\
Large $\downarrow$ & \textbf{3.761} & 7.915 & \textcolor{IISDeltaGreen}{\ensuremath{\mathbf{+4.154}}} & 5.027 & \textcolor{IISDeltaGreen}{\ensuremath{\mathbf{+1.266}}} \\
Small $\downarrow$ & \textbf{9.133} & 7.440 & \textcolor{IISDeltaRed}{\ensuremath{\mathbf{-1.693}}} & 7.148 & \textcolor{IISDeltaRed}{\ensuremath{\mathbf{-1.985}}} \\
Weighted $\downarrow$ & \textbf{6.044} & 9.775 & \textcolor{IISDeltaGreen}{\ensuremath{\mathbf{+3.731}}} & 6.814 & \textcolor{IISDeltaGreen}{\ensuremath{\mathbf{+0.770}}} \\
\bottomrule
\end{tabular*}
\par\endgroup
\label{i2sasset:mechanism_exact}
\label{tab:rq4_component_effects}
\end{table}

\begin{figure}[!t]
\centering
\includegraphics[width=\linewidth]
{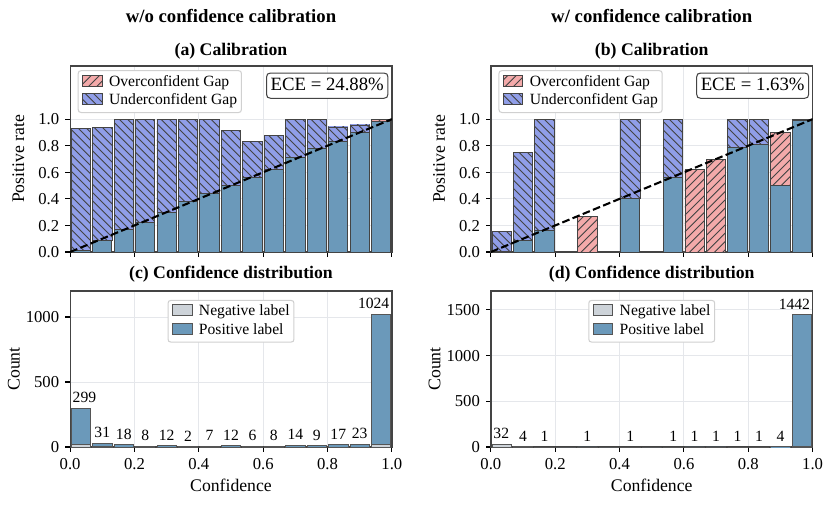}
\caption{\textbf{Proposal confidence calibration.}
Columns compare Qwen3-8B without and with the confidence adapter on the same
1,490 labeled deployment contexts from 134 ALFWorld tasks with
DeepSeek-V4-Flash. Panels (a,b) show reliability diagrams and panels (c,d)
show label-conditioned confidence distributions. ECE decreases from 24.88\%
to 1.63\% using 15 equal-width confidence bins.}
\label{i2sasset:rq4_calibration_confidence}
\label{fig:rq4_calibration_confidence}
\end{figure}

\paragraph{Calibration improves the deployment operating point.}
Relative to the configuration without confidence calibration, full I2S raises
ALFWorld score by 5.22 points while reducing LM Use by 24.01 percentage
points. Interventions fall from 2.84 to 1.43 per task, and large-model output
drops from 7.915k to 3.761k tokens per task. After small-model usage is
included, weighted token usage decreases from 9.775k to 6.044k per task.
The configuration without skills and confidence calibration also has a lower
score, higher LM Use, and higher weighted token usage than full I2S.

\paragraph{Calibration concentrates supported proposals at high confidence.}
The detailed confidence distributions complement the ROC--AUC and
risk--coverage results in Figure~\ref{fig:confidence_ablation}. After
calibration, locally supported proposals concentrate near high confidence,
while unsupported proposals move toward the low-confidence region. The
resulting ECE reduction from 24.88\% to 1.63\% aligns proposal confidence with
the local execution evidence used by the intervention controller.
Therefore, better calibrated action assessment reduces unnecessary
large-model intervention, while reusable skills continue to support later decisions.

\endgroup

%% file: appendix_D_prompts.tex
\FloatBarrier %
\section{Prompt Templates and Runtime Interfaces}
\label{app:prompts}

This appendix documents the runtime interfaces used by I2S for small-model
action generation, proposal confidence assessment, and post-task skill
induction. The prompt panels reproduce the natural-language instructions used
in the experiments. Their wording is preserved exactly, with only line breaks
and JSON indentation adjusted for readability. Benchmark-specific instructions
extend the shared actor prompt with the native action grammar of each
environment.

\paragraph{Actor and confidence prompts.}

At each decision step, the actor receives the current task, visible environment
state, interaction history, and active skill snapshot. It proposes one
benchmark-native action and records any skill identities that directly inform
the decision. The confidence scorer then evaluates this proposal under the same
visible decision context.

The benchmark-specific action constraints in
Prompts~\ref{prompt:alfworld}--\ref{prompt:scienceworld} are appended to the
shared actor instruction. The same confidence instruction is used for adapter
training and deployment, and the proposal confidence score is defined in
Equation~\ref{eq:app_confidence}.

\paragraph{Skill induction.}

After task completion, skill induction receives the completed visible
trajectory, eligible intervention anchors, and the active skill state from the
source task. These inputs provide the execution evidence and trajectory context
used to identify and compile a reusable procedural residual. The complete
induction instruction further specifies the evidence fields, revision rules,
benchmark-native vocabulary, and serialization requirements.

\paragraph{Benchmark-specific instructions.}

The shared actor interface is paired with benchmark-specific constraints that
map semantic skill guidance to executable environment actions. These
instructions define the native action grammar and grounding rules used in
ALFWorld, WebShop, and ScienceWorld.

\paragraph{Runtime interfaces.}
\label{app:induction_schema}

Structured actor and induction outputs record skill use, evidence provenance,
and cross-task updates consistently. The actor returns the three fields defined
in Prompt~\ref{prompt:actor}. \texttt{analysis} contains a concise decision
rationale, \texttt{action} contains exactly one benchmark-native action, and
\texttt{skill\_refs} records the identity and version of each supplied skill
that directly informs the proposal. The controller parses the action before
environment execution and stores the declared skill references with the
corresponding decision opportunity.

\begingroup

\begin{AppPromptPanel}{prompt:actor}{Shared actor instruction}
You control an agent in an interactive environment. Complete the given task efficiently.

Use only the task instruction, observations, interaction history, and action guidance supplied in the conversation. Produce exactly one next environment action.

Return exactly one JSON object with analysis, action, and skill\_refs fields:\par
{\ttfamily\setlength{\parskip}{0pt}
\{\par
\hspace*{1em}"analysis": "one concise sentence",\par
\hspace*{1em}"action": "the next environment action",\par
\hspace*{1em}"skill\_refs": []\par
\}\par}

Use standard JSON escaping; do not put a backslash before an apostrophe. Do not use Markdown fences, XML tags, extra keys, or text outside the JSON object.

Treat different complete names as distinct entities. Never substitute a shorter or similar visible name for an entity explicitly named by the task; when that named entity is not currently visible, choose a grounded navigation or inspection action instead.

When a supplied reusable procedure actually informs your proposed action, declare its exact skill\_id and integer version in skill\_refs, e.g. [\{"skill\_id":"skill-0001","version":1\}]. Otherwise use []. Only reference procedures present in this context. This declaration is an analysis record and never an environment command.

Before choosing an action, read any supplied skill card and check its observable applicability against the current state. When an applicable card supplies the procedural relation used for this action, briefly mention that relation in analysis and cite its exact skill ID/version in skill\_refs. If no card informs the action, return an empty skill\_refs list. Do not cite a skill just because it is present.
\end{AppPromptPanel}

\begin{AppPromptPanel}{prompt:reliability}{Confidence instruction: training and deployment}
Assess whether the proposed next environment action is reliable and useful in the supplied visible state. Judge only this action, not whether the entire task is solved. Ground exact object identity, destination, possession and ordering in the task, current observation, admissible actions, and interaction history. Admissibility alone does not establish useful progress. A repeated information action whose result is already known may fail to make progress; a valid acquisition or return to a required source can still be necessary. Use supplied procedural guidance only when its observable conditions hold. Do not invent hidden locations or assume a proposed action was executed.

Return exactly \code{CONFIDENT} when the proposal is a supported useful next action, otherwise \code{UNCERTAIN}. These are the only two reliability labels. Do not explain the answer.
\end{AppPromptPanel}

\begin{AppPromptPanel}{prompt:induction}{Skill induction instruction: opening excerpt}
Induce one compact, reusable semantic procedural skill after the completed task, using eligible localized intervention evidence. This is ONE joint evidence-interpretation and induction call. Output a JSON object with exactly two keys: \code{evidence\_interpretation} and \code{skill\_proposal}. Both may be null if no supported addition/refinement exists. Prefer a short useful supported relation; a skill need not solve the entire task.

\textbf{Scientific meaning:} I=observable applicability, P=ordered semantic procedure, O=observable verification. Semantic operators are guidance for an acting model, NEVER literal environment commands. No final success, hidden evaluator, future task, or remembered object location may support a skill. The counterfactual outcome of a withheld SMALL proposal is UNKNOWN, even if a teacher command has an observed effect. An immediate navigation anchor supports arrival/state observation only; it does not establish that an alternative failed or that a search order is optimal. Explain the procedural relation the observation supports, without claiming causal performance benefit beyond it.

Read the completed chronological trajectory as context. Only \code{eligible\_anchors/}\allowbreak\code{local\_evidence} support new procedural content. \code{lossless-}\allowbreak\code{reference-}\allowbreak\code{pool-v1} \code{\$ref} fields expand to exact fragments, not summaries. Every claimed new operation and outcome must be directly supported by cited local action/observation pairs. Do not turn a small observation into a complete generic task recipe. The induction should FIRST identify a missing prerequisite, order, observation/verification, or recovery relation, THEN construct a skill realizing that relation. Use one consistent role binding across all cited anchors in a proposal; cite a small sufficient subset.
\end{AppPromptPanel}

\begin{AppPromptPanel}{prompt:alfworld}{ALFWorld: native action constraints}
ALFWorld uses lower-case environment commands. Select exactly one currently admissible action, retaining its exact entity names and numbers. Primitive capabilities include look, inventory, go to RECEPTACLE, open RECEPTACLE, close RECEPTACLE, take OBJECT from RECEPTACLE, move OBJECT to RECEPTACLE, clean OBJECT with TOOL, heat OBJECT with APPLIANCE, cool OBJECT with APPLIANCE, use OBJECT, examine OBJECT, examine RECEPTACLE, slice OBJECT with TOOL, and help. Availability depends on the current state; the supplied admissible action list is authoritative. The task instruction's word "put" is realized by the admissible "move ... to ..." command. "search", "put", "place", "find", "navigate", and procedural role placeholders are not literal environment commands.
External skills describe applicability, an ordered procedure, and verification. Resolve their roles from this task's own instruction and visible observations. To realize high-level inspection, select an admissible go to command for a visible receptacle, use its arrival observation, and open it only if the observation and admissible actions permit. Inventory checks use inventory; object acquisition uses take ... from ...; placement uses move ... to .... Execute only the next applicable primitive. A skill cannot override current admissibility or establish a hidden object's location. After a rejection, use the new visible feedback and admissible actions to realize the next step. Never emit a sentence from a skill as a command.

Semantic skill realization: a card's uppercase operators, predicate strings and role names are non-executable guidance. Bind roles to this task's current entities; determine which observable conditions hold now. Skip steps whose outcome is already visibly established. Choose the next useful native action from the CURRENT admissible list, preserving the complete string exactly. Never output NAVIGATE(...), LOCATE(...), INSPECT(...), VERIFY(...), a predicate, or a procedural sentence as action. For INSPECT use the arrival/opening observation already obtained before spending another action. Declaring a skill means its applicable relation actually informed this proposed action, not merely that a skill was shown.
\end{AppPromptPanel}

\begin{AppPromptPanel}{prompt:webshop}{WebShop: native action constraints}
WebShop accepts only search[query] and click[visible text] actions. On a search page, replace \textless{}your query\textgreater{} with your own concise query. On other pages, copy a currently visible click target exactly. Opening a currently visible product candidate from search results is a reversible inspection step, not a purchase commitment. Do not request help solely because its attributes require product-page inspection; when the exact candidate click target is visible and no visible fact contradicts the current request, open it and verify on the product page. Before buying, click every requested product option; seeing an option on the page does not select it. In text\_rich observations, only [clicked button] marks a selected option; plain [button] marks an unselected option. Immediately before buying, inspect the current observation for every value requested in the task. If any requested value is still shown as plain [button], click that value first; click[buy now] is not yet allowed. Never infer selection merely from availability or earlier reasoning. If you open Description, Features, or Reviews, use click[\textless{} prev] to return to the product page. Purchasing is performed only with click[buy now].
\end{AppPromptPanel}

\begin{AppPromptPanel}{prompt:scienceworld}{ScienceWorld: native action constraints}
ScienceWorld provides either exact current actions or action patterns below. When exact actions are shown, copy one of them verbatim and do not construct an unlisted action. When a shown action contains OBJ, replace each OBJ with an object or location name grounded in the task instruction, current observation, previous environment responses, or reusable context. Do not output OBJ itself. The standard visible observation includes the action response, current room, and inventory. If the rendered state is ambiguous, use a currently listed inspection action. If the environment explicitly asks you to choose a numbered action, use one of the displayed numbers exactly.
\end{AppPromptPanel}

\endgroup

%% file: appendix_E_discussion_limitations.tex
\FloatBarrier %
\section{Discussion}
\label{sec:discussion}

\textbf{I2S turns selective assistance into cumulative adaptation.}
Conventional small--large collaboration uses stronger models to resolve difficult
decisions as they arise. I2S extends this interaction by converting supported
interventions into reusable skills that remain available to later tasks. Earlier
assistance can therefore change how the small model acts in the future, even
though the parameters of both models remain fixed.

\textbf{Reusable skills extend the value of an intervention beyond its source task.}
An intervention creates immediate value by resolving the current difficulty
and longer-term value when it reveals a procedure that can be reused later. The streamwise
results are consistent with this pattern. As skills accumulate, later tasks achieve
stronger performance with less large-model involvement. 

\textbf{Selective intervention and reusable skills play complementary roles.}
Confidence calibration provides the signal for deciding when stronger capability is needed,
while skill acquisition preserves the reusable knowledge exposed by that
assistance. The two mechanisms operate at different timescales. Intervention
improves the current decision, and skills improve later decisions when the same
procedural structure reappears. Their combination allows I2S to progressively
shift more work to the small-model path while retaining access to the large
model when stronger capability is still required.

\clearpage
\endgroup